\documentclass[11pt]{article}
\usepackage[preprint]{acl}
\usepackage{times}
\usepackage{latexsym}
\usepackage[T1]{fontenc}
\usepackage[utf8]{inputenc}
\usepackage{microtype}
\usepackage{amsmath,amssymb,amsthm}
\usepackage{booktabs}
\usepackage{graphicx}
\usepackage{tikz}
\usetikzlibrary{positioning,arrows.meta}
\usepackage{hyperref}
\usepackage{adjustbox,placeins,xurl}
\definecolor{pblue}{HTML}{165D79}
\definecolor{porange}{HTML}{A13F16}

\newtheorem{theorem}{Theorem}
\newtheorem{proposition}[theorem]{Proposition}
\newtheorem{corollary}[theorem]{Corollary}

\newcommand{\E}{\mathbb{E}}
\newcommand{\Prob}{\mathbb{P}}
\newcommand{\Var}{\operatorname{Var}}

\newcommand{\sgn}{\operatorname{sgn}}
\newcommand{\norm}[1]{\left\lVert #1\right\rVert}
\newcommand{\ind}{\mathbf{1}}

\title{Estimating and Certifying an LLM Judge's Order-Averaged Winner}

\author{
    Ibne Farabi Shihab$^{1,*}$\thanks{Corresponding author: ibnfarabishihab@gmail.com},
    Sanjeda Akter$^{1,*}$,
    Mubina Asrafi$^{2}$\\[0.5em]
    $^{1}$BRAC University, Dhaka, Bangladesh\\
    $^{2}$Ahsanullah University of Science and Technology, Dhaka, Bangladesh\\[0.5em]
    {\small $^{*}$Equal contribution}
}
\hypersetup{pdfauthor={},pdftitle={Estimating and Certifying an LLM Judge's Order-Averaged Winner}}
\begin{document}
\setlength{\emergencystretch}{1.8em}
\lefthyphenmin=3
\righthyphenmin=3
\hyphenation{CommonsenseQA SummEval PersonaChat}
\maketitle

\begin{abstract}
A language model may change its verdict when we reorder the responses it judges. How should we sample orders to find the response with the highest mean score? On MT-Bench, balancing positions improved recovery of this winner by 15.5--40.7 percentage points over eight distinct random orders. Yet on five-choice CommonsenseQA, 40 balanced calls recovered Mistral-7B's winner in 98.59\% of trials without once certifying it at 5\% risk. Independent calls recovered it less often but certified it in 65.04\% of trials. We separate the choice of orders from the way a sequential test receives their scores. Across three judges and two tests, replacing ten updates with one bounded average cost 26.03--41.45 extra evaluations. Balancing the orders changed the cost by less than half an evaluation. On matched MT-Bench pairs, balancing improved agreement with the exhaustive judge by 11.9--27.8 points over independent sampling, but agreement with voters by only 0.1--5.8. It also reinforced the judge's preferences where voters disagreed.
\end{abstract}

\section{Introduction}\label{sec:intro}

Suppose a large language model (LLM) scores four responses to a question and we can ask it to do so eight times. In which orders should we present the responses?

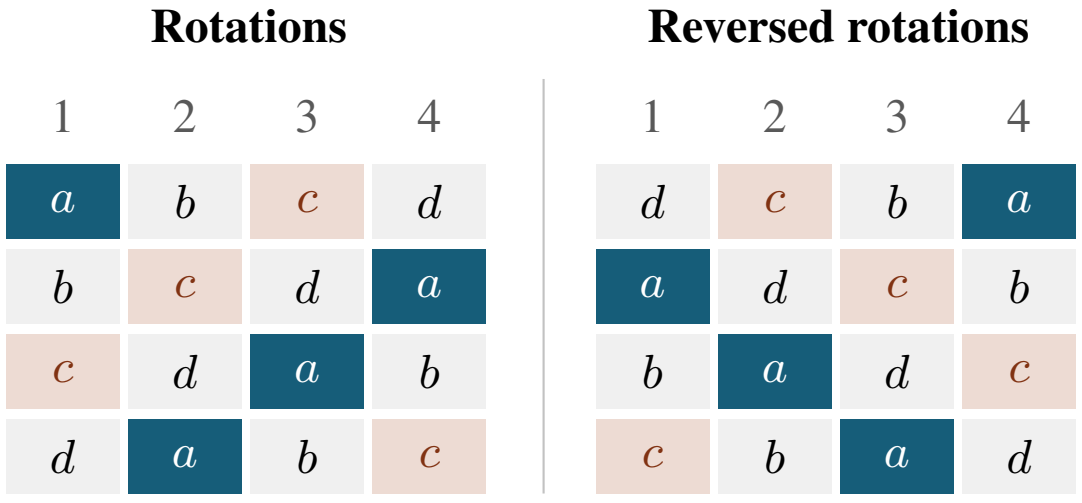
\begin{figure}[t]
\centering
\begin{tikzpicture}[x=1pt,y=1pt,inner sep=0pt,font=\small]
\foreach \o/\head in {0/Rotations,111/Reversed rotations}{
 \node[font=\small\bfseries] at (\o+46,91) {\head};
 \foreach \k in {0,1,2,3}{
  \node[font=\footnotesize,text=black!65] at (\o+11+23*\k,74) {\the\numexpr\k+1\relax};
  \foreach \r in {0,1,2,3}{
   \pgfmathtruncatemacro{\offset}{ifthenelse(\o>0,3-\k,\k)}
   \pgfmathtruncatemacro{\itemidx}{mod(\offset+\r,4)}
   \edef\letter{\ifcase\itemidx a\or b\or c\or d\fi}
   \ifcase\itemidx \def\bg{pblue}\def\fg{white}\or
     \def\bg{black!6}\def\fg{black}\or
     \def\bg{porange!19}\def\fg{porange!80!black}\or
     \def\bg{black!6}\def\fg{black}\fi
   \node[minimum width=21.4pt,minimum height=14pt,fill=\bg,text=\fg] at (\o+11+23*\k,58-16*\r){$\letter$};
  }
 }
}
\draw[black!24] (101.5,3)--(101.5,81);
\end{tikzpicture}
\caption{Eight ways to present four responses. Each row is one call and the columns are positions. Each response occupies every position twice. Yet $a$ and $c$ are never adjacent.}
\label{fig:orders}
\end{figure}

If the judge favors the first position \citep{zheng2023judging}, a response shown first several times has an advantage. Rotating a random order four ways and reversing each rotation gives every response two turns in every position (Figure~\ref{fig:orders}). We can then choose the response with the highest average score.

With four responses we can check our choice by scoring all 24 orders. We call the response with the highest mean over all orders the \emph{order-averaged winner}. As the list grows, this check soon becomes impractical. Even a prompt with 16 examples to reorder admits more than $2\times10^{13}$ presentations.

With a fixed budget, how often do we recover this winner? We call a match a \emph{recovery}. Alternatively, we may wish to keep sampling until we can limit the risk of naming the wrong winner. We call a declaration with this guarantee a \emph{certificate}. If the evidence is insufficient, we abstain.

The two criteria can lead to quite different choices. On five-choice CommonsenseQA we used Mistral-7B to score all 120 orders and replayed two ways of spending 40 calls. Four random orders, each expanded into ten rotations and reversals, recovered the winner in 98.59\% of trials. A sequential test given the four averages never issued a certificate. With 40 independent orders and an update after each draw, recovery fell to 96.21\%, yet the same test certified the winner in 65.04\% of trials.

Why should a more reliable estimate be harder to certify? We first identify which order effects disappear on averaging. We then measure separately the costs of waiting for ten calls to finish, combining their scores into a single observation and using ten related orders.

Finally, we ask whether better recovery of the judge's choice helps predict human preferences and whether fewer evaluations save time.

\section{Related work}\label{sec:related}

\paragraph{Choosing the presentations.}
The order of examples, passages and responses affects few-shot prediction, retrieval and evaluation \citep{lu2022ordered,liu2024lost,zheng2023judging}. One can estimate and correct a preference for particular answer labels \citep{zhao2021calibrate,zheng2024pride}, or aggregate rankings over shuffled lists \citep{tang2024permsc}. The choice of lists matters. \citet{decisionwilliams} study effects that survive rotation and use reversals and Williams designs to address them. A Williams design also balances which items immediately follow one another. We compare these designs at fixed cost after removing the advantage of avoiding repeated orders.

\paragraph{Choosing when to stop.}
With a cap on repeated comparisons one can stop when the remaining votes cannot change the majority \citep{vardasbi2025adaptive}. For generated answers, \citet{ota2026cite} test whether a specified answer is the unique mode even when the answer set is unknown. \citet{huang2026ascd} use answer distributions from reasoning trajectories to identify the mode. In our setting the candidates are known and every order supplies a score for each. The candidate with the largest mean may win few individual orders. We condition on a fixed table of scores, leaving variation in the judge itself \citep{li2026aijudges} outside the guarantee.

\section{Estimating the winner}\label{sec:target}

\subsection{What is averaged?}

We may reorder passages while scoring a fixed list of answers. We therefore distinguish the $n\ge2$ movable items from the set $\mathcal A$ of $A\ge2$ candidates. An order $\pi$ places item $\pi(p)$ in position $p$. Write $G=S_n$ for the group of all $N=n!$ permutations.

Fix the question, lists, judge and scoring procedure. Each order gives one score $f_a(\pi)$ per candidate $a$. Its mean $\mu_a$ is the expectation under uniform sampling,
\begin{equation}
 f_a:G\longrightarrow[0,1],\qquad
 \mu_a=\E_{\pi\sim G}f_a(\pi).
 \label{eq:target}
\end{equation}
For a letter verdict, we normalize the probabilities of the allowed letters and assign them back to the responses. Thus $a$ in Figure~\ref{fig:orders} retains its identity as its letter changes.

Let $a_\star$ be the unique maximizer of $\mu_a$ when one exists. Its lead over the runner-up is
\begin{equation}
\Delta=\mu_{a_\star}-\max_{b\ne a_\star}\mu_b>0 .
\label{eq:margin}
\end{equation}
At a fixed budget, recovery is the probability that the sample leader $\widehat a$ equals $a_\star$ under the specified tie rule.

\subsection{What does balance remove?}\label{sec:position}

Consider a single score $f=f_a$ with mean $\mu$. Start with a uniform random order $U$, the \emph{anchor}. A design $D$ specifies $m$ rearrangements $d_j\in G$ with nonnegative weights $w_j$ summing to one. The resulting \emph{block} contains the orders $Ud_j$, where $(Ud_j)(p)=U(d_j(p))$. Its average is
\begin{equation}
 Z_D(U)=Q_Df(U)=\sum_{j=1}^{m}w_j f(Ud_j).
 \label{eq:block}
\end{equation}
Each order is uniform, so $\E Z_D=\mu$. For $K$ independent anchors the variance of the average is $\Var(Z_D)/K$. With $\sigma^2=\Var(f(U))>0$, dividing by the variance $\sigma^2/(mK)$ for the same number of independent orders gives
\begin{equation}
 \rho_D(f)=\frac{m\Var(Z_D)}{\sigma^2}.
 \label{eq:costratio}
\end{equation}
A ratio below one favors the block for estimating this score.

A block is \emph{position-balanced} if every item receives weight $1/n$ in every position for every anchor. Both the $n$ cyclic rotations $C_n$ and the $2n$ rotations and reversals $D_n$ ($n\ge3$) have this property with equal weights. Figure~\ref{fig:orders} illustrates this second, dihedral design for $n=4$.

\paragraph{Additive position effects.}
Suppose that placing item $i$ in position $p$ contributes $C_{ip}$ to the score \citep{piepho2021oofa}. Let $\mathcal V_1$ be the space of additive functions $L_C$ below. With $\boldsymbol1$ the vector of ones, the centering constraints identify the coefficients.
\begin{equation}
 L_C(\pi)=\sum_{p=1}^{n}C_{\pi(p),p},\quad
 C\boldsymbol1=0,\quad C^\top\boldsymbol1=0.
 \label{eq:additive}
\end{equation}
How much of the variation in an arbitrary score can we explain in this way? Write $\norm{g}_2^2=\E|g(U)|^2$.
\begin{theorem}[Position effects]\label{thm:projection}
For the centered score $h=f-\mu$, set
\begin{equation}
 c_{ip}=\E[h(\pi)\mid\pi(p)=i],\qquad
 C_{ip}=\frac{n-1}{n}c_{ip}.
 \label{eq:conditionalcontrast}
\end{equation}
Then $g_1=L_C$ is the least-squares projection of $h$ onto $\mathcal V_1$ and
\begin{equation}
 \norm{g_1}_2^2=\frac{n-1}{n^2}\sum_{i,p} c_{ip}^2 .
 \label{eq:projectionenergy}
\end{equation}
Every position-balanced design has $Q_Dg_1=0$.
\end{theorem}

Indeed, in a balanced block each $C_{ip}$ occurs with weight $1/n$, so the row sums cancel. We call $\norm{g_1}_2^2/\sigma^2$ the \emph{additive share} of the variance. Only the residual $h-g_1$ can vary across balanced blocks.

\paragraph{Interactions.}
In Figure~\ref{fig:orders}, $a$ and $c$ remain apart. If the score increases when they are adjacent, the block misses that increase altogether. Other starting orders keep them adjacent throughout. To quantify which interactions survive a given design, we use Fourier analysis on permutations \citep{diaconis1988group,huang2009fourier,mitchell2022sampling}.

A unitary representation maps each order to a unitary matrix and composition to matrix multiplication. It is irreducible if the matrices have no common nontrivial invariant subspace. Index the inequivalent irreducible representations by $\lambda$, writing $\rho_\lambda$ for the map and $d_\lambda$ for its dimension. Denote the constant representation by $\mathbf1$ and conjugate transpose by $^*$. The score and the design enter separately through
\begin{equation}
 \begin{aligned}
 \widehat f(\lambda)&=\E_U[f(U)\rho_\lambda(U)^*],\\
 B_D(\lambda)&=\sum_jw_j\rho_\lambda(d_j).
 \end{aligned}
 \label{eq:fourier}
\end{equation}
Let $\norm{M}_F^2$ sum the squared magnitudes of the entries of $M$.
\begin{theorem}[Block variance]\label{thm:spectrum}
For every design in Eq.~\eqref{eq:block},
\begin{equation}
 \Var(Z_D)=\sum_{\lambda\ne\mathbf1}d_\lambda
 \norm{B_D(\lambda)\widehat f(\lambda)}_F^2.
 \label{eq:exactvariance}
\end{equation}
\end{theorem}

For example, pairing an order with its reverse cancels the part of the score that changes sign and preserves the symmetric part. Appendix~\ref{app:complete-proofs} proves both theorems.

\paragraph{From scores to a decision.}
For each rival $b$, let $M_b=f_{a_\star}-f_b$ be the winner's lead, $\Delta_b=\E M_b$ its mean and $v_b=\Var(Q_DM_b)$ its block variance. To lose first place at least one estimated lead must be nonpositive. For $K$ independent blocks, Cantelli's one-sided variance inequality and a union bound give
\[
 \Prob(\widehat a\ne a_\star)
 \le \sum_{b\ne a_\star}\frac{v_b}{v_b+K\Delta_b^2}.
\]
What matters for recovery is the variation of each \emph{difference} relative to its mean. Reducing the variance of one response in isolation need not help.

\section{Certifying the winner}\label{sec:certification}

We have asked how often a sample recovers a known winner. In an audit we must decide from the sample alone when we have enough evidence to name one.

Fix a risk limit $\delta\in(0,1)$. On each table the probability over sampled orders of \emph{ever} declaring a wrong winner must be at most $\delta$. If the maximum is tied, any declaration is wrong. This guarantee applies before sampling. Error rates conditional on stopping early can be higher.

\subsection{What counts as an observation?}
\label{sec:finite-stopping}

A \emph{request} specifies an order. With a cache only a first visit costs a \emph{distinct evaluation}. A statistical \emph{update} uses a new observation. An independent uniform draw permits an update even on a cache hit. A fresh block supplies one independent average, however many evaluations it costs.

\paragraph{Exact completion.}
The cache itself may settle the decision. After $k$ distinct evaluations let $S_a$ sum the scores of candidate $a$ on these orders. Each of the $N-k$ unseen orders can reduce a lead by at most one. Hence $a$ wins on every completion of the table if
\[
 S_a-S_b>N-k\qquad\text{for every } b\ne a.
\]
We check this condition after each new evaluation in cached audits, including within a block.

\paragraph{Interval separation.}\label{sec:margin}
Even when unseen orders could reverse a lead, we can use a confidence sequence, a sequence of intervals covering the mean simultaneously at all rounds \citep{howard2021timeuniform}. We allocate risk $\delta/A$ per candidate and intersect successive intervals. One lower endpoint above every rival's upper endpoint certifies a winner by a union bound.

In the empirical Bernstein (EB) sequence we use \citep{waudbysmith2024betting}, the radius at update $t$ includes $\log(2A/\delta)$ divided by the sum of $t$ weights chosen from past observations. Each weight is at most $1/2$. For $A=5$ and $\delta=0.05$, the radius is therefore at least $2\log(200)/t$. Through update 21 each interval contains $1/2$, whatever the scores. With ten orders per update, statistical separation requires at least 220 requests.

\paragraph{Could a different test decide in four blocks?}
The 120 orders of five items fall into 12 disjoint sets of ten rotations and reversals, called \emph{cosets}. Independent uniform anchors draw cosets with replacement. Give all orders in six cosets a score vector $v$ and those in the other six the same vector with its two largest entries exchanged. The population has a tie at the top.

Four draws nevertheless return $v$ four times with probability at least $2^{-4}=0.0625$. At 5\% risk a deterministic test observing only the means must abstain on this sequence, even for $v=(1,0,0,0,0)$. This argument concerns repeated identical means. The argument leaves open what a test that sees the orders themselves could do.

\subsection{Testing the lead directly}

We can also test the lead directly. For each rival $b$ we bet against the hypothesis that candidate $a$ has no advantage, $\mu_a\le\mu_b$ \citep{waudbysmith2020without,waudbysmith2024betting}. At update $t$ let $Y_{a,t}$ denote an individual score or a completed block average. The rescaled difference
\[
 X_t=(1+Y_{a,t}-Y_{b,t})/2
\]
lies in $[0,1]$. Under the null its conditional mean given the past is at most $h_t=1/2$ for independent uniform draws or independently anchored blocks.

A \emph{traversal} draws orders uniformly without replacement. Under the null the sum of the $N$ rescaled differences cannot exceed $N/2$. Subtracting the observed sum gives the following bound on the next conditional mean,
\begin{equation}
 h_t=\left[\frac{N/2-\sum_{s<t}X_s}{N-t+1}\right]_{[0,1]},
 \label{eq:finite-null}
\end{equation}
where brackets clip to $[0,1]$. For each betting fraction $c\in\{0.25,0.50,0.75,0.95\}$ we start a product at one and multiply it at each update by
\[
 1+\frac{c(X_t-h_t)}{\max\{h_t,10^{-12}\}}.
\]
The \emph{wealth} $W_{ab,t}$ is the average of the four products. We use a threshold $T>1$.

\begin{proposition}[Pairwise stopping]\label{prop:finite-winner}
Declare $a$ when $W_{ab,t}\ge T$ for every rival $b$ at the same update. For any fixed table, the probability of ever making a wrong declaration is at most $A/T$. Thus $T=A/\delta$ suffices, even if the maximum is tied and exact completion is also available.
\end{proposition}

\begin{proof}
Under a true null the factors are nonnegative with conditional mean at most one. The wealth is thus a nonnegative supermartingale starting at one. By Ville's inequality it reaches $T$ with probability at most $1/T$. For every $a$ that is not the unique winner, fix a rival $b(a)$ with $\mu_{b(a)}\ge\mu_a$. These rivals depend only on the table. To declare $a$ we must cross against $b(a)$. There are at most $A$ such comparisons, including ties. Exact completion adds no errors.
\end{proof}

\begin{table*}[t]\centering\small\setlength{\tabcolsep}{3pt}
\begin{adjustbox}{max width=\linewidth}\begin{tabular}{@{}lrrrrrll@{}}\toprule
Judge & $Q$ & Distinct & Williams & Balanced & $D_4$ & Balanced $-$ distinct & $D_4$ $-$ balanced\\\midrule
Llama-3.2-1B & 79 & 40.2 & 67.3 & 67.3 & 70.5 & $+27.1\,[+22.1,+32.3]$ & $+3.2\,[-2.6,+8.6]$\\
Llama-3.2-3B & 80 & 54.6 & 85.2 & 83.7 & 84.6 & $+29.0\,[+22.9,+35.3]$ & $+0.9\,[-3.6,+5.3]$\\
Qwen2.5-1.5B & 79 & 48.1 & 79.5 & 79.6 & 82.7 & $+31.5\,[+26.2,+36.9]$ & $+3.1\,[-1.1,+7.2]$\\
Qwen2.5-7B & 79 & 71.6 & 87.0 & 87.1 & 89.9 & $+15.5\,[+10.3,+21.1]$ & $+2.8\,[-0.1,+5.6]$\\
OLMo-2-1B & 79 & 35.6 & 75.4 & 76.3 & 78.9 & $+40.7\,[+36.0,+45.4]$ & $+2.6\,[-2.8,+7.9]$\\
OLMo-2-7B & 80 & 64.0 & 85.7 & 84.7 & 85.8 & $+20.7\,[+16.1,+25.5]$ & $+1.1\,[-3.3,+5.4]$\\
\bottomrule\end{tabular}\end{adjustbox}
\caption{Exact MT-Bench recovery (\%) from eight distinct orders. $Q$ counts eligible questions. Distinct uses all eight-order sets, Balanced the 255 position-balanced sets and Williams the 15 unions of disjoint Williams blocks. Each set in a family is equally likely. Differences are percentage points. The 95\% confidence intervals adjust over six comparisons for Balanced versus Distinct and twelve for $D_4$ versus Balanced or Williams.}\label{tab:exact-main}
\end{table*}

\subsection{Can we use a partly read block?}

Applying a union bound over all ordered pairs gives the conservative threshold $T_0=A(A-1)/\delta$. For five choices at 5\% risk, Proposition~\ref{prop:finite-winner} lowers it from 400 to 100. A second improvement is to check a block before reading its last order.

Replace each unread rescaled difference by zero in the block average. This gives a lower bound on $X_t$. Since every factor increases with $X_t$, crossing against all rivals at the lower bounds guarantees a crossing on the completed block. We can release the decision early. Only complete blocks enter the running products.

How much can these changes save? For independent blocks the largest wealth after $t$ updates is $H_t=\tfrac14\sum_c(1+c)^t$, attained when every rescaled difference equals one.

\begin{proposition}[Best possible cost]\label{prop:floor}
Consider independent $D_5$ blocks, the four betting fractions above, an empty cache, exact completion and a cap of at least 110 requests. Over all fixed tables, the minimum expected number of distinct evaluations is 60.44 at threshold 400 with full blocks. At 100 it is 58.85 with full blocks and 58.34 with the partial check.
\end{proposition}

\begin{proof}
At threshold 100, $H_8=82.15$ and $H_9=151.88$ to two decimals. With six known scores in block nine, the largest lower bound on wealth is $H_8+0.2(H_9-H_8)<100$. Seven can suffice. Let $K$ count distinct cosets in the first eight blocks and let $I$ indicate a new ninth coset. Statistical stopping costs at least $10K+7I$ evaluations. Exact completion needs at least 61 as $S_a-S_b\le k$. Giving the same candidate score one and all others zero on every order attains $\min\{61,10K+7I\}$ on every path. Averaging over coset draws gives 58.34. With complete blocks, the first possible crossing is at update nine for 100 and eleven for 400 (Appendix~\ref{app:floor}).
\end{proof}

\section{Experiments}\label{sec:experiments}\label{sec:exp-setup}

The lower bound considers the most favorable possible scores. How does the choice of orders affect actual decisions? For the small lists we scored every order and stored the score vectors. A \emph{replay} reveals a vector when its order is requested. All schedules therefore face the same judge on the same question. Unless specified otherwise, we use a single forward pass to score the verdict letters. The baseline draws independent, identically distributed (IID) uniform orders with replacement. The \emph{exhaustive judge} ranks candidates by their means across all rows.

\paragraph{Uncertainty.}
We average replays within questions and resample whole questions, keeping schedules and judges paired. The main comparisons use 50,000 bootstrap draws for 95\% confidence intervals (CIs). These intervals describe variation across questions. A certificate controls error over orders for one question. We prespecified the fixed-budget and sequential comparisons. The subset enumeration, cost decomposition and matched vote analysis are exploratory.

\subsection{Do balanced positions improve recovery?}
\label{sec:exp-agree}

We start with the eight calls in Figure~\ref{fig:orders}. On each of 80 MT-Bench questions \citep{zheng2023judging}, six judges scored four first-turn responses in all 24 orders. We used Llama-3.2 (1B and 3B), Qwen2.5 (1.5B and 7B) and OLMo-2 (1B and 7B), where B denotes billion parameters. We excluded questions with an exhaustive lead of at most $10^{-12}$ and broke estimated ties by candidate index.

\paragraph{Controlling for repeated orders.}
Eight IID draws give only $24[1-(23/24)^8]=6.93$ distinct orders on average. A comparison with $D_4$ would therefore combine two effects. To isolate balance we enumerated all $\binom{24}{8}=735{,}471$ eight-order subsets. Of these, 255 give every response two turns in each position. We compared uniform sampling from these 255 sets with uniform sampling from all subsets.

Recovery rose by 15.5--40.7 percentage points (pp) across judges (Table~\ref{tab:exact-main}). All six simultaneous intervals excluded zero. For the exhaustive winner the median additive share of score variance ranged from 82.8\% to 99.7\% across judges. By Theorem~\ref{thm:projection}, all 255 balanced sets remove this component.

\paragraph{Does the choice of balanced set matter?}
Only three sets are dihedral. Another construction uses two disjoint Williams blocks, each of which places every ordered pair of responses next to one another exactly once. There are 15 such unions. Restricting the 255 sets to $D_4$ added 0.93--3.15 pp. Relative to Williams, $D_4$ changed recovery by $-0.58$ to $+3.54$ pp. All twelve simultaneous intervals included zero.

The designs do leave different residuals, as Theorem~\ref{thm:spectrum} allows. On OLMo-2-7B the root mean squared error in the winner's lead over the runner-up was 0.04941 for $D_4$ and 0.04445 for Williams. Despite the larger error, $D_4$ recovered the winner slightly more often.

\subsection{Why does certification take longer?}
\label{sec:exp-cert}

We return to the 40-call example. Qwen2.5-7B, Mistral-7B and Llama-3-8B scored all 120 orders of 80 five-choice CommonsenseQA questions \citep{talmor-etal-2019-commonsenseqa}. We replayed 32 schedules per question at 5\% risk with a cap of 960 requests. These bets used $T_0=400$ and completed updates. The lower threshold and partial check in Proposition~\ref{prop:floor} are analytical comparisons.

\begin{table}[t]\centering\small\setlength{\tabcolsep}{3.7pt}
\begin{adjustbox}{max width=\linewidth}\begin{tabular}{@{}lrrrr@{}}\toprule
&\multicolumn{2}{c}{Recovery} &\multicolumn{2}{c}{Certified}\\
\cmidrule(lr){2-3}\cmidrule(l){4-5}
Judge & IID & $D_5$ & IID & $D_5$\\\midrule
Qwen2.5-7B & 98.32 & 98.75 & 83.83 & 0.00\\
Mistral-7B & 96.21 & 98.59 & 65.04 & 0.00\\
Llama-3-8B & 97.70 & 98.67 & 85.12 & 0.00\\
\bottomrule\end{tabular}\end{adjustbox}
\caption{CommonsenseQA at 40 requests (\%). Recovery uses all 40 scores, giving a tie within $10^{-12}$ zero credit. Certification uses betting with threshold 400 and exact completion, with one update per IID draw or per completed $D_5$ block.}\label{tab:forty-main}
\end{table}

\begin{table*}[t]\centering\footnotesize\setlength{\tabcolsep}{3.2pt}
\begin{adjustbox}{max width=\linewidth}\begin{tabular}{@{}lrrrrccc@{}}\toprule
 & \multicolumn{4}{c}{Mean distinct evaluations} & \multicolumn{3}{c}{Paired difference in distinct evaluations [simultaneous 95\% CI]}\\
\cmidrule(lr){2-5}\cmidrule(l){6-8}
Judge & A & B & C & D & B$-$A (wait) & C$-$B (aggregate) & D$-$C (design)\\\midrule
\multicolumn{8}{l}{\emph{Empirical Bernstein intervals}}\\
Qwen2.5-7B & 33.01 & 37.81 & 68.87 & 68.93 & $+4.80$ [$+4.12$, $+5.41$] & $+31.05$ [$+27.63$, $+33.81$] & $+0.06$ [$-0.03$, $+0.16$]\\
Mistral-7B & 47.72 & 51.20 & 77.23 & 77.21 & $+3.48$ [$+2.74$, $+4.22$] & $+26.03$ [$+21.48$, $+30.13$] & $-0.02$ [$-0.16$, $+0.11$]\\
Llama-3-8B & 34.88 & 39.44 & 71.21 & 71.26 & $+4.55$ [$+3.86$, $+5.20$] & $+31.78$ [$+28.33$, $+34.49$] & $+0.05$ [$-0.03$, $+0.13$]\\
\addlinespace[2pt]\multicolumn{8}{l}{\emph{Pairwise betting}}\\
Qwen2.5-7B & 23.56 & 29.69 & 68.87 & 68.44 & $+6.12$ [$+5.18$, $+6.93$] & $+39.18$ [$+34.75$, $+42.60$] & $-0.43$ [$-0.60$, $-0.24$]\\
Mistral-7B & 39.23 & 43.69 & 77.23 & 76.79 & $+4.46$ [$+3.45$, $+5.47$] & $+33.54$ [$+27.65$, $+38.86$] & $-0.44$ [$-0.63$, $-0.25$]\\
Llama-3-8B & 23.91 & 29.76 & 71.21 & 70.81 & $+5.85$ [$+4.93$, $+6.69$] & $+41.45$ [$+36.60$, $+45.26$] & $-0.40$ [$-0.60$, $-0.23$]\\
\bottomrule\end{tabular}\end{adjustbox}
\caption{CommonsenseQA costs over 80 questions and 32 replays per question. B delays release, C averages ten draws per update and D balances their positions. Differences use unrounded means. Intervals adjust across nine EB contrasts or 24 betting contrasts covering both block sizes. Betting used $T_0=400$.}\label{tab:timing-controls}
\end{table*}

We scored recovery using a strict lead greater than $10^{-12}$ after all 40 requests, and counted any certificate released by then. The four $D_5$ blocks recovered at least 98.59\% of winners, yet none could be certified by this rule (Table~\ref{tab:forty-main}). Four updates yield at most $H_4=7.84$, below even the smaller threshold of 100. Exact completion needs at least 61 evaluations. Neither route to a certificate is open at 40.

\paragraph{Separating three costs.}
We varied one part of the procedure at a time for both EB intervals and pairwise betting. All procedures checked exact completion after each new evaluation. We counted distinct evaluations through release or the cap.

\begin{description}
\item[A.] Draw IID orders, update on every draw and release the first valid decision immediately.
\item[B.] Keep the draws and updates in A. Record the first decision but release it at the next multiple of ten requests.
\item[C.] Keep B's draws and release times. Supply one mean per candidate for each group of ten, treating it as one observation in $[0,1]$.
\item[D.] Keep C's test and release times. Replace the ten independent orders by the ten rotations and reversals of a fresh anchor.
\end{description}

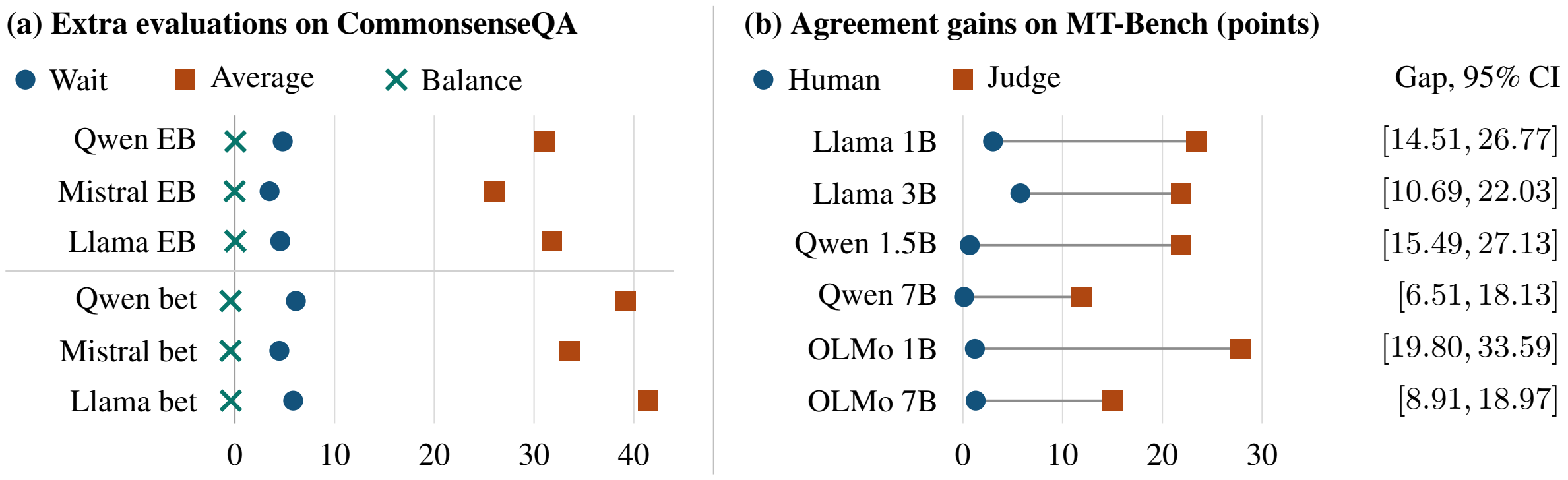
\begin{figure*}[t]
\centering
\definecolor{ordblue}{HTML}{13527B}
\definecolor{ordorange}{HTML}{AF4711}
\definecolor{ordteal}{HTML}{08766B}
\begin{tikzpicture}[x=1mm,y=1mm,font=\footnotesize,inner sep=0pt]
\node[anchor=west,font=\small\bfseries] at (0,45) {(a) Extra evaluations on CommonsenseQA};
\node[anchor=west,font=\small\bfseries] at (74,45) {(b) Agreement gains on MT-Bench (points)};
\draw[black!25] (71,0)--(71,47);
\fill[ordblue] (2,39.6) circle (1mm);
\node[anchor=west] at (4.3,39.6) {Wait};
\fill[ordorange] (17,38.6) rectangle (19,40.6);
\node[anchor=west] at (20.5,39.6) {Average};
\draw[ordteal,very thick] (38.2,38.6)--(40.2,40.6) (38.2,40.6)--(40.2,38.6);
\node[anchor=west] at (41.6,39.6) {Balance};
\fill[ordblue] (76,39.6) circle (1mm);
\node[anchor=west] at (78.4,39.6) {Human};
\fill[ordorange] (95,38.6) rectangle (97,40.6);
\node[anchor=west] at (98.4,39.6) {Judge};
\node[anchor=east] at (156,39.6) {Gap, 95\% CI};
\foreach \v in {0,10,20,30,40} {
 \draw[black!14] ({23+\v},5.1)--({23+\v},36);
 \node at ({23+\v},2) {\v};
}
\foreach \v in {0,10,20,30} {
 \draw[black!14] ({96+\v},5.1)--({96+\v},36);
 \node at ({96+\v},2) {\v};
}
\draw[black!38] (23,5.1)--(23,36);
\draw[black!18] (0,20.4)--(67,20.4);
\foreach \model/\y/\delay/\avg/\design in {
 Qwen EB/33.4/4.80/31.05/0.06,Mistral EB/28.4/3.48/26.03/-0.02,Llama EB/23.4/4.55/31.78/0.05,
 Qwen bet/17.4/6.12/39.18/-0.43,Mistral bet/12.4/4.46/33.54/-0.44,Llama bet/7.4/5.85/41.45/-0.40}{
 \node[anchor=east] at (19.3,\y) {\model};
 \fill[ordblue] ({23+\delay},\y) circle (1mm);
 \fill[ordorange] ({22+\avg},{\y-1}) rectangle ({24+\avg},{\y+1});
 \draw[ordteal,very thick] ({22+\design},{\y-1})--({24+\design},{\y+1}) ({22+\design},{\y+1})--({24+\design},{\y-1});
}
\foreach \model/\y/\human/\judge/\lo/\hi in {
 Llama 1B/33.4/3.02/23.43/14.51/26.77,Llama 3B/28.2/5.76/21.91/10.69/22.03,
 Qwen 1.5B/23.0/0.69/21.85/15.49/27.13,Qwen 7B/17.8/0.12/11.86/6.51/18.13,
 OLMo 1B/12.6/1.20/27.82/19.80/33.59,OLMo 7B/7.4/1.28/15.01/8.91/18.97}{
 \node[anchor=east] at (93.6,\y) {\model};
 \draw[black!45,line width=0.7pt] ({96+\human},\y)--({96+\judge},\y);
 \fill[ordblue] ({96+\human},\y) circle (1mm);
 \fill[ordorange] ({95+\judge},{\y-1}) rectangle ({97+\judge},{\y+1});
 \node[anchor=east] at (156,\y) {$[\lo,\hi]$};
}
\end{tikzpicture}
\caption{Two effects of the order schedule. (a) The cost of waiting (B minus A), averaging (C minus B) and balancing (D minus C) for EB intervals and pairwise bets. (b) Gains from $D_4$ over eight IID calls on the same response pairs. Intervals for the judge gain minus the human gain adjust over all six judges.}\label{fig:two-effects}
\end{figure*}

Consider the EB test on Qwen. Immediate release took 33.01 evaluations on average. Waiting for a batch raised this to 37.81. We then gave the test the mean of each group of ten on the same stream. The mean cost rose to 68.87 evaluations, already close to the 68.93 for the balanced design.

Thus the difference C minus B measures how much of the penalty arises before we introduce any dependence among orders. For EB intervals, waiting cost 3.48--4.80 evaluations. Averaging cost a further 26.03--31.78, accounting for 86.5--88.3\% of the increase from A to D (Table~\ref{tab:timing-controls}). Balancing changed the cost by at most 0.061. On Qwen, the intervals settled 2,334 of 2,560 replays in B. In C and D the cache settled every replay before the intervals separated.

Betting gave the same pattern (Figure~\ref{fig:two-effects}a). Averaging cost 33.54--41.45 evaluations and balancing saved 0.40--0.44. We repeated the comparison with groups of two. Averaging cost 6.08--8.73 and replacing the two independent orders by a reversal pair saved 1.45--3.76.

\paragraph{How much can early release recover?}
At a fixed threshold the partial check can save at most four evaluations on any path. Until six of ten orders are known, the lower bound on each rescaled mean is at most $1/2$ and the wealth cannot grow. Lowering the threshold can also change the crossing block. Even with both changes, the best possible mean cost for $D_5$ is 58.34. On the same unanimous table, the threshold of 100 requires just nine IID draws, or 8.71 distinct evaluations in expectation. These minima do not estimate average savings on benchmark questions.

\paragraph{When enumeration is infeasible.}
On 100 BoolQ questions \citep{clark2019boolq} the six MT-Bench models scored yes and no while we reordered 16 labeled examples. A budget of 128 requests allowed 128 individual updates but only four $D_{16}$ updates. With EB intervals, IID certified 76--98 questions per judge. Every $D_{16}$ test abstained. Without an exhaustive reference we can count certificates but cannot measure recovery.

\subsection{Whose preference do we recover?}\label{sec:external}

On MT-Bench question 85, every $D_4$ block recovered Llama-3.2-3B's preference for GPT-4 over GPT-3.5-turbo. Eight IID draws did so 62.1\% of the time. The two voters split on this pair. Whichever response the sample preferred, it agreed with exactly one voter.

\paragraph{Comparing the same pairs.}
To separate agreement with the judge from agreement with people we need the same decision under both criteria. We therefore ask, for each vote with a strict preference, which of the same two responses the sample ranks higher. After reserving four questions for a separate label calibration study, we required a unique exhaustive winner and a strict exhaustive preference on the voted pair. This left 454--457 votes on 75--76 questions per judge. We weighted questions equally and gave estimated ties half credit under both criteria.

Replacing eight IID draws by $D_4$ improved agreement with the exhaustive judge by 11.9--27.8 pp and with voters by 0.1--5.8 pp (Figure~\ref{fig:two-effects}b). All six simultaneous intervals for the difference between these gains excluded zero.

Let $G_{\rm judge}$ and $G_{\rm human}$ denote the two gains. Divide the votes into those on which the exhaustive judge and voter agree and those on which they disagree. Let $G_+$ and $G_-$ be the contributions of these groups to the judge gain, retaining their weights in the full sample. On a disagreement any gain against the judge costs exactly as much against the voter. Thus
\[
G_{\rm judge}=G_+ + G_-,\qquad
G_{\rm human}=G_+ - G_-.
\]
If the judge agrees with a fraction $p$ of the weighted votes, the conditional gains in matching the judge are $g_+=G_+/p$ and $g_-=G_-/(1-p)$ for $0<p<1$. It follows that
\[
 G_{\rm human}=p g_+-(1-p)g_- .
\]

\paragraph{Does a better judge help?}
The six judges agreed with voters on 52.8--65.7\% of votes. On the same 454 votes, Qwen2.5-7B agreed more often than Qwen2.5-1.5B (65.7\% versus 55.1\%), yet gained less against voters (0.12 versus 0.69 pp). For the larger judge, $G_+=5.99$ and $G_-=5.87$ pp. Their sum gives 11.86 pp against the judge. Their difference leaves 0.12 pp against voters. Conditional on disagreement the gain in matching the judge was 17.1 pp, nearly twice the 9.1 pp on agreements. Better reproduction of the judge was most pronounced on the pairs where it cost agreement with voters.

\paragraph{Generating a reason before the verdict.}
We next asked Qwen2.5-14B to compare four summaries on each of 48 SummEval articles \citep{fabbri-etal-2021-summeval}. It generated up to 48 tokens greedily before scoring the verdict letters. We evaluated all 24 orders and compared $D_4$ with 10,000 eight-draw IID schedules per article. We split first-place credit among tied leaders and gave pairwise ties half credit. We averaged over pairs within articles, then over articles.

Winner recovery rose from 86.4\% to 93.1\%, a gain of 6.7 pp $[2.8,10.8]$. On 278 pairs with unequal ratings, the exhaustive judge agreed with experts on 71.3\%. Expert agreement improved by 0.2 pp $[-0.8,+1.3]$.

Restricting the comparison to rating gaps of at least one point left 77 pairs from 26 articles. Exhaustive agreement reached 93.3\%, but IID already agreed with experts on 90.2\% and $D_4$ on 90.5\%. The gain was $0.3$ pp $[-2.0,+2.2]$. Intervals use 12,000 paired article resamples and adjust over four contrasts. Selecting clearer pairs leaves little room to improve and changes the mix of examples.

\subsection{Do fewer evaluations save time?}\label{sec:live}

In a fresh set of CommonsenseQA replays we paired each IID stream with the traversal obtained by deleting repeats. With a bet after each draw, traversal saved 1.14--2.85 distinct evaluations across judges. All three simultaneous intervals excluded zero. Would savings of this size eliminate an inference batch?

\begin{table}[!tbp]\centering\small\setlength{\tabcolsep}{3.5pt}
\begin{adjustbox}{max width=\linewidth}\begin{tabular}{@{}llrl@{}}\toprule
Judge & Comparator & Saving (\%) & 95\% CI\\\midrule
Granite-8B & IID & $-0.75$ & $[-2.35,+0.77]$\\
 & Williams & $-0.07$ & $[-1.79,+1.58]$\\
Qwen-14B & IID & $+0.03$ & $[-1.35,+1.43]$\\
 & Williams & $+0.17$ & $[-1.40,+1.81]$\\
\bottomrule\end{tabular}\end{adjustbox}
\caption{PersonaChat elapsed-time saving for unseen-order traversal relative to each comparator. All policies check after batches of twelve new orders on the same 60 dialogues. A positive value means faster traversal. Intervals account for all four comparisons.}\label{tab:live-matched}
\end{table}

We timed traversal, cached IID and Williams schedules on one NVIDIA L40S. To isolate serving cost, all three used exact completion alone. We included tokenization, inference, synchronization and every prompt in the final batch.

On 60 PersonaChat dialogues \citep{mehri-eskenazi-2020-usr}, Granite-3.3-8B and Qwen2.5-14B each judged five replies. We checked the lead every twelve new orders, so a decision on the tenth cost as much as one on the twelfth. All three schedules recovered every reference winner. The winning reply had the highest mean human rating, allowing ties, on 44 dialogues for Granite and 46 for Qwen. Traversal took 3.571 seconds per dialogue for Granite and 4.032 for Qwen. Its savings ranged from $-0.75\%$ to $+0.17\%$ (Table~\ref{tab:live-matched}). All four intervals fell short of the prespecified 10\% saving with full recovery.

On 40 SummEval articles with four summaries each, all schedules matched 39 reference decisions per judge at batch sizes one and four. The reference used batches of twelve. Granite abstained on a numerical tie. For Qwen the two leading summaries exchanged places between batches of one and twelve. Even the serving configuration can change the winner.

\section{Discussion}\label{sec:discussion}

Why was traversal so close to cached IID in the live comparison? With independent uniform requests, the first order to miss the cache is uniform among the unseen orders. This is precisely the next draw under traversal. When both methods use only exact completion, they can therefore evaluate the same sequence of new orders. A repeated request costs a lookup. With a bet after each draw, that same request can also change the evidence for stopping.

This distinction matters when implementing a test. When a service batches independent orders, it can update the test on each draw and record the first crossing, even if a later update takes the statistic below threshold. It need only wait to release the answer. Within a balanced block the orders share an anchor, so treating them as independent would invalidate the argument. Exact completion and the partial check remain available.

What would change with a stronger judge? If $g_+=g_-=g$, the voter gain is $(2p-1)g$. At 80\% agreement, 60\% of the judge gain would then carry over. The Qwen comparison shows why the equality matters. To test the effect of judge quality we would keep the responses and votes fixed and measure both conditional gains for a stronger judge.

\section{Conclusion}\label{sec:conclusion}

The eight calls in Figure~\ref{fig:orders} remove additive position effects exactly. To a test of block means they supply just one observation. In our experiments, combining scores in this way accounted for most of the extra cost of certification. Balancing also made the judge easier to reproduce where voters disagreed, limiting the gain in human agreement.

\FloatBarrier
\label{pg:main-end}
\clearpage
\section*{Limitations}\label{sec:limitations}

\paragraph{What is fixed.}
We condition on the question, candidate list, model and scoring procedure. On MT-Bench, a preference for a letter is inseparable from a preference for the position it labels. A change in numerical precision or batch size may also change the table, as the SummEval example illustrates. Permuting items must preserve the question. Changing the chronology of a narrative, for instance, may change its answer.

\paragraph{Decoding.}
With stochastic decoding each call samples both an order and a realization of the score. Caching one realization per order supports a certificate for that realized table. The exact completion argument does not extend to an average over future decodings.

\paragraph{Judges and voters.}
Most experiments obtain letter probabilities in one forward pass. The six MT-Bench judges have one to seven billion parameters. Our one experiment with generated explanations uses a 14B judge on 48 articles and limits the greedy explanation to 48 tokens. It changes both model and task, so we cannot isolate the effect of generating reasons. Longer explanations, sampled verdicts and larger judges could give different results. High agreement on selected SummEval pairs provides no estimate for a stronger judge on the full set of MT-Bench votes.

\paragraph{Stopping rules.}
The cost minima apply to the specified mixture of bets with independently drawn blocks. They leave open what a rule exploiting the dependence within a block could achieve. The benchmark replays used the all-pairs threshold and complete statistical updates. They do not measure the typical effect of lowering the threshold or releasing partway through a block.

\paragraph{Comparisons.}
We compare schedules within each protocol. The tasks use different rules for scoring ties, and the eligible questions sometimes differ across judges. Our exploratory comparisons warrant replication on new questions.

\section*{Ethical considerations}
An order average can reproduce a biased preference precisely. It also inherits omissions in the candidate list. In a separate reading experiment on HotpotQA \citep{yang2018hotpotqa}, only 44\% of the fixed answer lists contain the gold answer (Appendix~\ref{app:gold-coverage}). We therefore distinguish recovery of the judge's choice from candidate coverage and agreement with independent judgments. We used released judgments and collected no new human ratings.

\section*{Use of AI}
We used an AI assistant to help write and test code, draft and edit the manuscript, prepare figures, develop and check mathematical arguments, and check consistency across sections.

\clearpage
\begingroup
\emergencystretch=1em
\bibliography{references}
\endgroup
\clearpage

\appendix
\makeatletter
\@addtoreset{table}{section}
\@addtoreset{figure}{section}
\@addtoreset{theorem}{section}
\makeatother
\renewcommand{\thetable}{\Alph{section}\arabic{table}}
\renewcommand{\thefigure}{\Alph{section}\arabic{figure}}
\renewcommand{\thetheorem}{\Alph{section}\arabic{theorem}}
\providecommand{\theHtable}{}
\providecommand{\theHfigure}{}
\providecommand{\theHtheorem}{}
\renewcommand{\theHtable}{app.\Alph{section}.\arabic{table}}
\renewcommand{\theHfigure}{app.\Alph{section}.\arabic{figure}}
\renewcommand{\theHtheorem}{app.\Alph{section}.\arabic{theorem}}

\raggedbottom
\renewcommand{\dblfloatpagefraction}{0.67}
\renewcommand{\dbltopfraction}{0.88}
\renewcommand{\topfraction}{0.88}
\renewcommand{\textfraction}{0.1}
\setcounter{dbltopnumber}{3}
\setcounter{topnumber}{3}
\setcounter{totalnumber}{6}

\section*{Guide to the appendices}
The proofs and the experiments in the paper can be read in parallel. Each entry below links a question in the main text to its supporting analysis.

\begingroup\small
\setlength{\tabcolsep}{3pt}
\begin{adjustbox}{max width=\linewidth}\begin{tabular}{@{}llp{.68\columnwidth}@{}}
\toprule
App. & Paper & Contents\\\midrule
\ref{app:protocols} & \ref{sec:exp-setup} & Score tables, models and sampling units\\
\ref{app:complete-proofs} & \ref{sec:position} & Position effects and variance proofs\\
\ref{app:sequential-proofs} & \ref{sec:certification} & Partial checks, exact minimum costs and the interval implementation\\
\ref{app:orders} & \ref{sec:exp-agree} & All balanced sets of eight orders\\
\ref{app:audits} & \ref{sec:exp-cert} & Waiting, averaging, cache use and traversal\\
\ref{app:comparisons} & \ref{sec:external} & Matched votes and generated explanations\\
\ref{app:serving-studies} & \ref{sec:live} & Batch size, reference decisions and time\\
\bottomrule
\end{tabular}\end{adjustbox}
\endgroup

The numerical supplement gives the larger comparisons across tasks, including the uncached audits, checks on new judges, translation rankings and experiments with designs selected from pilot data.

\section{Score tables and experimental protocols}\label{app:protocols}

We index each score by question, order and candidate identity. For example, the letter A can name different MT-Bench responses on two calls. Averaging across orders gives each response's reference score. A sequential replay reveals the same scores in the order requested by the audit.

\begin{table*}[!tp]\centering\small\setlength{\tabcolsep}{4pt}
\begin{adjustbox}{max width=\linewidth}\begin{tabular}{@{}p{.18\textwidth}p{.43\textwidth}p{.34\textwidth}@{}}\toprule
Study & Tasks and judges & What is measured\\\midrule
Exhaustive estimation & BoolQ (4--6 demonstrations), HotpotQA (5 passages), MT-Bench (4 responses), six core judges & Score variance and recovery at equal call counts\\
Finite menus & TL;DR, RACE High, CommonsenseQA, with Qwen2.5-7B, Mistral-7B, Llama-3-8B, fresh Qwen3-4B/Granite-3.3-8B and nested Qwen2.5-14B/Granite panels & Distinct evaluations until certification under a common cache\\
Large order spaces & BoolQ with 16 demonstrations, six core models and separate live and gold checks & Held-out variance, capped certification and gold accuracy\\
External evaluation & MT-Bench, SummEval and WMT22, including Qwen2.5-14B generating a rationale on SummEval & Human pairwise preferences, expert ratings and translation rankings\\
Live workloads & SummEval and PersonaChat with Granite-3.3-8B and Qwen2.5-14B & Exhaustive-reference agreement, submitted prompts and elapsed time\\
\bottomrule\end{tabular}\end{adjustbox}
\caption{Five uses of an order schedule. Each measurement uses the source question, post, article or dialogue as its sampling unit. Appendix~\ref{app:study-scope} indexes the individual panels.}\label{tab:study-map}
\end{table*}

\subsection{What changes across tasks?}\label{app:study-scope}

A reading task permutes demonstrations or passages while keeping the answer fixed. A judging task permutes the candidates themselves. We therefore map the probability of each displayed letter back to the response it names. Table~\ref{tab:study-scope} gives the scoring rule for each task. We abbreviate CommonsenseQA as CSQA.

\begin{table*}[!tp]\centering\small\setlength{\tabcolsep}{3.7pt}
\begin{adjustbox}{max width=\linewidth}\begin{tabular}{@{}p{.19\textwidth}p{.26\textwidth}p{.16\textwidth}p{.30\textwidth}@{}}\toprule
Task and list size & Judges & Readout & Target and stopping rule\\\midrule
BoolQ 4--6, HotpotQA 5, MT-Bench 4 & Llama-3.2 (1B/3B), Qwen2.5 (1.5B/7B), OLMo-2 (1B/7B) & One score per candidate & Exact enumeration, equal-call recovery and independent-block stopping\\
BoolQ 16 & Six core models, with separate SmolLM/Mistral gold checks & Yes/no scores & Held-out variance, fixed-budget gold, capped certification\\
TL;DR 2, RACE 4, CSQA 2--5 & Qwen-7B, Mistral-7B, Llama-8B, Granite-8B, Qwen-4B/14B & Remapped letters & Exhaustive reference, matched completion and pairwise stopping, cached calls\\
SummEval 10, WMT22 6 & Qwen-1.5B, SmolLM-1.7B, Mistral-7B & Remapped choices & Fixed budget, expert scores or ranking concordance\\
SummEval 4, PersonaChat response menus & Granite-8B, Qwen-14B & Remapped letters & Full reference and common stopping checks, synchronized service clock\\
SummEval 4, generated reasons & Qwen2.5-14B & Rationale then verdict & All 24 orders, eight-call recovery and expert concordance\\
\bottomrule\end{tabular}\end{adjustbox}
\caption{Scope of the experimental comparisons. In the core reading tasks the permuted elements are demonstrations or passages, while the judges permute the candidate responses themselves.}\label{tab:study-scope}
\end{table*}

\subsection{Constructing the score tables}\label{app:expdetails}

\paragraph{BoolQ.}
We score \emph{yes} and \emph{no} after a sequence of labeled demonstrations \citep{clark2019boolq}, normalizing over the two answers. We use \texttt{google/boolq} at revision \texttt{35b264d}. For each of 100 validation questions with passages of at most 90 words, we choose six training demonstrations with passages of at most 50 words, preserving the natural label mix. The first four and first five form the smaller lists. Enumeration at six demonstrations uses the first 60 questions. For the sixteen-item study we add ten demonstrations sampled without replacement from the same pool and use all 100 questions.

The system prompt reads ``You answer yes/no questions about a passage. Reply with one word: yes or no.'' Each example consists of a user turn with the passage and question followed by an assistant turn giving the answer. We move the two turns together.

\paragraph{HotpotQA.}
Here the items are documents \citep{yang2018hotpotqa}. We take 100 questions from the distractor validation split at revision \texttt{1908d6a}. Each receives the two gold paragraphs and the first three short distractors, with a limit of 70 words per paragraph. Each document retains its title and identifier. We restrict answers to one to five words and exclude yes/no questions. The system prompt reads ``Answer the question using the documents. Reply with only the short answer, with no explanation.''

To keep the candidate list independent of the sampled orders, we present the documents once in alphabetical order to Phi-3.5-mini-instruct \citep{abdin2024phi3} at revision \texttt{2fe1924}. Deterministic beam search uses eight beams and generates at most 24 new tokens. We keep the first four distinct normalized answers without adding the gold answer. Two questions yield only one candidate and are ineligible for certification. We score an answer by exponentiating its mean token log probability.

\paragraph{MT-Bench.}
We use the 80 questions in \texttt{lmsys/\allowbreak mt\_\allowbreak bench\_\allowbreak human\_\allowbreak judgments} at revision \texttt{f7d2896} \citep{zheng2023judging}. We retain the first 400 words of the first-turn responses of GPT-4, Claude-v1, GPT-3.5-turbo and Vicuna-13B-v1.2. The judge sees the responses labeled A through D. We ask for one letter and instruct the judge to ignore response order and length. Normalizing over these four letters gives the probabilities we assign back to the responses. For external evaluation we retain all first-turn expert votes comparing any two of these systems.

\paragraph{Models and precision.}
The six instruction-tuned checkpoints come from three families, Llama-3.2 \citep{grattafiori2024llama3}, Qwen2.5 \citep{qwen2025qwen25} and OLMo-2 \citep{olmo2025olmo2}. We give the first seven characters of each Hugging Face commit below.

\begin{itemize}\small\raggedright
\item \texttt{meta-llama/Llama-3.2-1B-Instruct} (\texttt{9213176}) and \texttt{meta-llama/Llama-3.2-3B-Instruct} (\texttt{0cb88a4}).
\item \texttt{Qwen/Qwen2.5-1.5B-Instruct} (\texttt{989aa79}) and \texttt{Qwen/Qwen2.5-7B-Instruct} (\texttt{a09a354}).
\item \texttt{allenai/OLMo-2-0425-1B-Instruct} (\texttt{48d788e}) and \texttt{allenai/OLMo-2-1124-7B-Instruct} (\texttt{470b1fb}).
\end{itemize}

One forward pass over each prompt supplies the scores without generating a token. We use bfloat16 weights and activations, with the output head and log-softmax in 32-bit floating point at the scored positions. We use scaled dot-product attention without a key--value cache, Transformers 4.51.3, Tokenizers 0.21.1 and each model's own chat template. We keep the Llama-3.2 date at the template's fallback value. The separate experiment in Appendix~\ref{app:rationale} generates a rationale before the verdict.

To ensure that all schedules refer to the same scores, we batch the orders lexicographically. A batch contains 16 sequences, reduced to eight when the longest exceeds 1,600 tokens and to four above 3,000 tokens. We enumerate all orders through $n=6$. At $n=16$ we score 128 random pilot orders and four independently anchored blocks of $D_{16}$, for a total of 256 scores per candidate. This split separates the sample used to predict performance from the one used to assess it.

\subsection{Comparisons and sampling units}\label{app:protocol}

For a fixed question, sampling the rows of its table gives the distribution of an estimate over orders. We average repeated schedules within that question. To estimate uncertainty over questions, we then resample whole questions within each model and setting, carrying their candidates, scores and paired schedules together. When several judges answer the same questions, a joint comparison resamples their records together. We use the analogous source article, post or dialogue as the unit in other tasks.

\paragraph{Comparing designs.}
Let $e$ leave positions unchanged, $r(p)=n+1-p$ reverse them and $c$ move each position to the next, wrapping the last to the first. We give equal weights to $\{e,r\}$ for a reversal pair, to the $n$ powers $c^k$ for $C_n$ and to $c^k,c^kr$ for $D_n$, $0\le k<n$. Every block receives a fresh uniform anchor. We also use two designs from numerical integration. Kernel herding successively selects representative orders using a Mallows kernel with parameter 4 and 25 candidates per step. Sobol permutations map a low-discrepancy sequence to orders by Algorithm~4 of \citet{mitchell2022sampling}.

\paragraph{Prespecified comparisons.}
The registered studies cover fixed-budget recovery, uncached sequential certification and a comparison of distinct evaluations under a shared cache for three judges (Appendix~\ref{app:finite-cache}). The nested-list and live-service protocols specified a 10\% reduction in distinct evaluations and in elapsed time, respectively. We report recovery and cost separately.

\paragraph{Additional analyses.}
We applied Holm's correction to the 90 contrasts at $2n$ calls and compared the 255 balanced eight-order subsets with all eight-order subsets in an exploratory analysis. The release-time controls and paired preference decomposition are exploratory and use separate score-file digests and resampling seeds. For the matched traversal comparison we fixed the betting threshold before replay with new seeds. The numerical supplement gives the separate decision criteria for the replication on new questions. 

\subsection{Repeated scoring and computation}

To distinguish order effects from numerical variation, we repeated forward passes in two controls using the same scoring code with Transformers 4.44.2 and eager attention for Phi-3.5-mini-instruct. The first control used that model and Qwen2.5-1.5B-Instruct on BoolQ and HotpotQA, scoring the gold answer on HotpotQA. It covered every order for 100 questions with five items and 30 with six. At six items the median order variance was 75.5 times the noise measured by repeating the scoring pass. The second control used Qwen2.5 models of sizes 0.5B, 1.5B, 3B and 7B on the same 30 six-paragraph HotpotQA questions.

The first control and the six-model study share 130 combinations of query and item count. On overlapping BoolQ inputs, the Qwen2.5-1.5B variance shares agree with the six-model estimates in the numerical supplement to within $10^{-14}$. Scoring for the six-model study used 21.9 A10G GPU-hours. Computing the spectra and analyzing the stored scores took 2.0 CPU instance-hours.

\section{How much variation remains in a block?}\label{app:complete-proofs}

\noindent\emph{Section~\ref{sec:position} uses position balance to remove the additive component of a score.}

\subsection{Variance over random anchors}

Fix an answer and write $f$ for its score, $\mu$ for its uniform mean on the finite group $G$, and $\sigma^2$ for its variance. All inner products and squared norms of functions in this appendix use the uniform distribution. In particular, $\|h\|_2^2=\E|h(U)|^2$ for a uniform anchor $U$. The block in Equation~\eqref{eq:block} uses the same $U$ in each of its $m$ terms. We call the resulting list $Ud_1,\ldots,Ud_m$ a random shift of the design. To compute its variance, we need to know how translating the argument of $f$ changes its Fourier coefficients.

With the Fourier normalization of Equation~\eqref{eq:fourier}, Plancherel's identity is
\[
\E|f(U)|^2=\sum_\lambda d_\lambda\norm{\widehat f(\lambda)}_F^2 .
\]
\begin{proof}[Proof of Theorem~\ref{thm:spectrum}]
For the $j$th term put $V=Ud_j$. Right multiplication permutes the elements of $G$, so $V$ is uniform. The representation matrices in Equation~\eqref{eq:fourier} are unitary. Consequently
\[
 \begin{aligned}
 \E[f(Ud_j)\rho_\lambda(U)^*]
 &=\E[f(V)\rho_\lambda(Vd_j^{-1})^*]\\
 &=\rho_\lambda(d_j)\widehat f(\lambda).
 \end{aligned}
\]
Multiplying by $w_j$ and summing gives
\begin{equation}
 \widehat{Q_Df}(\lambda)=B_D(\lambda)\widehat f(\lambda).
 \label{eq:orientation}
\end{equation}
 The multiplication by $B_D(\lambda)$ is on the left because taking the conjugate transpose reverses the order of the factors. The trivial representation contributes the unchanged mean $\mu$. Once we remove this term, Plancherel's identity gives the variance in Equation~\eqref{eq:exactvariance}. Finally,
$\|BM\|_F\le\|B\|_{\mathrm{op}}\|M\|_F$
for the Frobenius and operator norms. Here $\norm{\cdot}_{\mathrm{op}}$ denotes the largest singular value.
\end{proof}

Since a convex combination of unitary matrices has operator norm at most one, defining $E_\lambda(f)=d_\lambda\norm{\widehat f(\lambda)}_F^2$ and
$\alpha_D(\lambda)=\norm{B_D(\lambda)}_{\mathrm{op}}^2$ gives the bound
\begin{equation}
 \begin{gathered}
 \Var(Z_D)\le\sum_{\lambda\ne\mathbf1}\alpha_D(\lambda)E_\lambda(f),
 \\ 0\le\alpha_D(\lambda)\le1.
 \end{gathered}
 \label{eq:contraction}
\end{equation}

In many applications we can identify a component of the score that the design cancels without computing the full spectrum. The next result expresses the required size of that component in terms of the variance left over.

\begin{corollary}[Residual variance and call cost]
\label{cor:residual}
Suppose $\sigma^2>0$ and write $f-\mu=v+r$, with $v$ and $r$ centered and orthogonal. Suppose $Q_Dv=0$, $\|r\|_2^2\le\varepsilon\sigma^2$, and the restriction of $Q_D$ to a subspace containing $r$ has operator norm at most $\kappa$. Then
\begin{equation}
 \Var(Z_D)\le\kappa^2\varepsilon\sigma^2,
 \qquad \rho_D(f)\le m\kappa^2\varepsilon.
 \label{eq:residualcost}
\end{equation}
In particular, $m\varepsilon<1$ suffices for an improvement over independent sampling at equal cost.
\end{corollary}

\begin{proof}
The centered block average is $Q_Dr$. Its squared norm is at most $\kappa^2\|r\|_2^2$. Substituting the bound on $\|r\|_2^2$ gives the first inequality. Multiplication by $m/\sigma^2$ gives the second by Equation~\eqref{eq:costratio}. We may always take $\kappa=1$, since Jensen's inequality and the uniformity of each $Ud_j$ give
\[
 \E|Q_Dr(U)|^2\le\sum_jw_j\E|r(Ud_j)|^2=\|r\|_2^2 .
\]
\end{proof}

If the design leaves $r$ unchanged, the block pays for $m$ calls but sees only one value of the residual. An eight-call block of this kind must remove more than $7/8$ of the original variance to improve precision.

\subsection{Why the shift matters}

The preceding calculation averages over shifts. An evaluator who always uses the same list of orders might encounter large residuals precisely on that list. The following construction quantifies the resulting bias.

\begin{proposition}[Error on a fixed set of orders]
\label{prop:fixed}
Let $G$ have $N$ elements and let $D$ contain $m$ distinct, equally weighted elements of $G$, with $0<m<N$. Set $p=m/N$ and $r(g)=\ind\{g\in D\}-p$. Then
\begin{equation}
 \begin{gathered}
 \E r=0,\quad \|r\|_2^2=p(1-p),\\
 \left(\frac1m\sum_{d\in D}r(d)\right)^2=(1-p)^2.
 \end{gathered}
 \label{eq:fixedcounter}
\end{equation}
Suppose the average over $D$ equals the uniform mean for every function in a centered subspace $V$. Then $r\perp V$. For each nonzero real $v\in V$ there are scores $1/2+s(v+tr)$ in $[0,1]$ for which the fraction of variance due to $r$ tends to zero as $t\to0$. For every nonzero $t$ in this family, the ratio of squared bias to residual variance is $N/m-1$.
\end{proposition}

\begin{proof}
The residual equals $1-p$ on $D$ and $-p$ elsewhere, which gives Equation~\eqref{eq:fixedcounter}. Write $\E_D$ for the uniform average over $D$. Exact integration of $v$ gives
$\E[rv]=p(\E_Dv-\E v)=0$.
Since $G$ is finite, we can fix $s>0$ small enough to keep the score in $[0,1]$ for $|t|\le1$. By orthogonality, the residual accounts for a fraction
\[
 \frac{t^2\|r\|_2^2}{\|v\|_2^2+t^2\|r\|_2^2}
\]
of the variance. This tends to zero. The squared bias is $s^2t^2(1-p)^2$, whereas the residual variance is $s^2t^2p(1-p)$. Dividing gives $(1-p)/p=N/m-1$.
\end{proof}

For a fixed design one can instead use regularity assumptions or discrepancy bounds to control the integration error, as in \citet{mitchell2022sampling}. For the randomly shifted designs we need only identify the component that vanishes at every shift. In our application the most accessible such component is the effect of assigning one item to one position.

\subsection{The contribution of item position}

We now take $G=S_n$, the permutations of $n\ge2$ items. Write $X_{ip}(\pi)=\ind\{\pi(p)=i\}$ and $P_\pi=(X_{ip}(\pi))$. The centered additive space $\mathcal V_1$ in Equation~\eqref{eq:additive} consists of sums $L_C$ of item--position effects. To recover the projection of $h=f-\mu$ onto this space, we ask how much knowing the item at one position changes the expected score.

\begin{proof}[Proof of Theorem~\ref{thm:projection}]
Let $c_{ip}=\E[h\mid\pi(p)=i]$. For fixed $p$, the $n$ possible items are equally likely, so $\sum_i c_{ip}=n\E h=0$. For fixed $i$ the same argument applies to the $n$ possible positions, giving $\sum_p c_{ip}=0$.

Consider any matrix $C$ whose rows and columns sum to zero. Conditional on $\pi(p)=i$, the remaining items are uniform over the other positions. Hence
\[
 \begin{aligned}
 \E[L_C\mid\pi(p)=i]
 &=C_{ip}+\frac1{n-1}\sum_{q\ne p}\sum_{j\ne i}C_{jq}\\
 &=\frac n{n-1}C_{ip}.
 \end{aligned}
\]
Taking $C_{ip}=(n-1)c_{ip}/n$ as in Equation~\eqref{eq:conditionalcontrast} therefore matches all the conditional means of $h$. The residual $h-L_C$ is orthogonal to each $X_{ip}$, hence to $\mathcal V_1$. The same calculation gives
\[
 \E L_C^2=\sum_{i,p}C_{ip}\E[L_CX_{ip}]
 =\frac1{n-1}\sum_{i,p}C_{ip}^2.
\]
Substituting the entries of $C$ gives Equation~\eqref{eq:projectionenergy}. Position balance then gives $Q_D L_C(u)=\sum_{i,p} C_{ip}/n=0$ for any anchor $u$.
\end{proof}

\paragraph{Number of independent effects.}
Every permutation uses one entry from each row and column. Adding a constant to any row or column changes the score by the same amount for every order. Subtracting row and column means and restoring the grand mean removes this ambiguity for centered scores. The $2n$ constraints have one redundancy because the row totals and column totals sum to the same number. The centered matrices thus have $n^2-(2n-1)=(n-1)^2$ free entries. The norm identity just proved makes the map $C\mapsto L_C$ injective on these matrices, so the function space has the same dimension.

To relate this count to Theorem~\ref{thm:spectrum}, let $\boldsymbol1$ be the vector of $n$ ones and $H=I-\boldsymbol1\boldsymbol1^\top/n$. The standard representation of $S_n$ permutes coordinates in the subspace perpendicular to $\boldsymbol1$. The entries of $HP_\pi H$ are $X_{ip}-1/n$, the matrix coefficients of this action in the projected coordinate vectors. They span $\mathcal V_1$. In particular, when $n=2$ the additive space is one-dimensional and carries the sole nontrivial representation.

\paragraph{Estimating the effects.}
The conditional means in the proof need not be estimated in separate experiments for each item and position. Every scored order contributes to $n$ of them. From $q$ independent uniform pilot orders $\pi_1,\ldots,\pi_q$ we form
\begin{equation}
 \widehat C=(n-1)H\left(\frac1q\sum_{s=1}^{q}f(\pi_s)P_{\pi_s}\right)H .
 \label{eq:projectionestimate}
\end{equation}
Indeed, the $(i,p)$ entry of $\E[n f(\pi)P_\pi]$ is $\mu+c_{ip}$. Multiplication by $H$ on both sides removes the constant and leaves $c$ intact. Thus $\E\widehat C=C$, and every sample gives zero row and column sums. A small pilot may still give imprecise estimates of the $(n-1)^2$ coefficients. Regularization or a lower rank can help, but the resulting fit must be evaluated on fresh orders.

\subsection{Pairing an order with its reversal}

A balanced design removes the whole additive space. A reversal pair removes a different component, which we can describe without fitting a single coefficient. Let $e$ be the identity, $r(p)=n+1-p$ the reversal and $Rf(u)=f(ur)$. Since $r^2=e$ and right multiplication preserves the uniform measure, $R$ is an isometry with $R^{-1}=R$. It is therefore self-adjoint. The operators $(I+R)/2$ and $(I-R)/2$ give the orthogonal projections
\begin{equation}
 \begin{aligned}
 f_+(u)&=\frac{f(u)+f(ur)}2,\\
 f_-(u)&=\frac{f(u)-f(ur)}2 .
 \end{aligned}
 \label{eq:reversal}
\end{equation}
Reversing an order leaves $f_+$ unchanged and changes the sign of $f_-$. The pair average keeps $f_+$ alone. Since $\E f_-=0$, we have $\Var(f)=\Var(f_+)+\|f_-\|_2^2$. With two calls the variance ratio is $2\Var(f_+)/\Var(f)$ for a nonconstant score. The pair helps precisely when reversal removes more than half of the original variance. This criterion concerns the action of one permutation, which can preserve part of an irreducible component and cancel the rest.

\subsection{Four items with a position effect and a parity effect}\label{app:finite-group}

To see the cost of a surviving effect, consider the following score on $S_4$. Write $\sgn(\pi)=1$ for an even permutation and $-1$ for an odd one. Set
\begin{equation}
 \begin{gathered}
 f_b(\pi)=\frac12+
 \frac14\left(\ind\{\pi(1)=1\}-\frac14\right)
 +b\sgn(\pi),\\ 0\le b\le\frac14 .
 \end{gathered}
 \label{eq:workedfamily}
\end{equation}
The scores lie in $[0,1]$ and have mean $1/2$. The first effect depends on whether item 1 occupies the first position. It has variance $3/256$. The parity term has variance $b^2$ and is orthogonal to the first effect because the remaining three items admit equally many even and odd arrangements when $\pi(1)=1$.

Consider two blocks of four orders. The first uses
$V_4=\{e,(12)(34),(13)(24),(14)(23)\}$.
It sends each position to each of the four positions once, but each permutation is even. After a uniform shift, all four orders therefore have the same parity. Only the parity term contributes to the variance, giving
\begin{equation}
 \Var(Q_{V_4}f_b)=b^2,\qquad
 \rho_{V_4}(f_b)=\frac{4b^2}{3/256+b^2}.
 \label{eq:v4ratio}
\end{equation}
The second block uses the four powers of a four-cycle. It also balances positions, but two powers are even and two are odd. Both terms cancel, so this block returns $1/2$ at every shift.

Reversal gives an intermediate comparison. On four items the reversal $(14)(23)$ is even, so the two calls share the parity term. Their average positional contribution is
$\frac18(\ind\{\pi(1)=1\}+\ind\{\pi(4)=1\}-1/2)$,
with variance $1/256$. The two effects remain orthogonal, giving a total variance of $1/256+b^2$.

\begin{table*}[!tp]
\centering
\caption{Exact variances for Equation~\eqref{eq:workedfamily}, computed over all 24 permutations. Each ratio compares the variance of the design with that of independent sampling at the same number of evaluations. Ratios below one favor the design. The four-cycle design has zero variance in every row.}
\label{tab:exact}
\begin{adjustbox}{max width=\linewidth}\begin{tabular}{rrrrr}
\toprule
$b$ & Single-order variance & $V_4$ block variance & $\rho_{V_4}$ & $\rho_{\mathrm{rev}}$\\
\midrule
$0$ & $3/256$ & $0$ & $0$ & $2/3$\\
$1/32$ & $13/1024$ & $1/1024$ & $4/13$ & $10/13$\\
$1/16$ & $1/64$ & $1/256$ & $1$ & $1$\\
$1/8$ & $7/256$ & $1/64$ & $16/7$ & $10/7$\\
$1/4$ & $19/256$ & $1/16$ & $64/19$ & $34/19$\\
\bottomrule
\end{tabular}\end{adjustbox}
\end{table*}

Table~\ref{tab:exact} shows that both reversal and $V_4$ break even with independent orders at $b=1/16$. For larger $b$, both lose precision at equal cost. By contrast, a control variate that subtracts the exact positional effect leaves variance $b^2$ after a single call. Ignoring its fitting and evaluation costs, the ratio is $b^2/(3/256+b^2)$, one quarter of the $V_4$ ratio. A pilot that estimates this effect from extra calls may consume the saving.

The same four orders illustrate why we randomize the starting order. Take $f(\pi)=\ind\{\pi\in V_4\}$. The mean on $S_4$ is $1/6$, but the unshifted block always returns one. Its squared bias of $25/36$ is five times the uniform variance of $5/36$, as Proposition~\ref{prop:fixed} predicts. A uniform shift removes this bias. Yet the shifted block lies either entirely inside $V_4$ or entirely outside it. Its average has the variance of one draw at the cost of four. This distinction between the number of calls and the number of observations is essential when the evaluator can stop as soon as a winner is certified.

\section{Sequential guarantees and implementation}\label{app:sequential-proofs}

\noindent\emph{Section~\ref{sec:certification} controls the risk of a wrong declaration at any time.}

\subsection{Pairwise stopping within an independently drawn block}\label{app:partial}
The benchmark replays updated block bets once per completed block. The partial check in Section~\ref{sec:finite-stopping} bounds the contribution of unread scores. Fix a pair $(a,b)$ and a fresh block $t$ with nonnegative weights $w_j$ summing to one. For each order in the block define the rescaled difference $x_j=(1+f_a(Ud_j)-f_b(Ud_j))/2$. At a set $J$ of positions already read, including any available cache entries, define
\[
 L_J=\sum_{j\in J}w_jx_j,\qquad
 X_t=L_J+\sum_{j\notin J}w_jx_j .
\]
Each $x_j$ lies in $[0,1]$, so $L_J\le X_t$ for every completion. Let $P_{c,t-1}$ be the product for this pair before the block, with $\mathcal C=\{0.25,0.50,0.75,.95\}$ the four betting fractions. For $h_t=1/2$ the mixture evaluated at $x$ is
\[
 W_{ab,t}(x)=\frac14\sum_{c\in\mathcal C}
 P_{c,t-1}\bigl(1+c(2x-1)\bigr).
\]
Nonnegative products and positive fractions imply $W_{ab,t}(L_J)\le W_{ab,t}(X_t)$. If all rival comparisons for a given candidate pass using their respective lower bounds, they pass at the same completed block. The event of an incorrect early declaration is contained in the event of an incorrect crossing on the conceptual sequence of completed blocks. Proposition~\ref{prop:finite-winner} therefore applies without an additional risk allocation. Intermediate bounds do not enter the running products. If the check fails, the original products are updated once at the end of the block.

This argument uses monotonicity within a block and independence of successive anchors. It does not give a sequence of independent observations within a block. The check can only save the unread part of the crossing block. Its effect on distinct evaluations depends on the cache.

\paragraph{Boundary cases in a traversal.}
The rescaled scores of a true null sum to at most $N/2$. Equation~\eqref{eq:finite-null} clips the remaining allowance to the feasible range. When $h_t=X_t=0$ the factor is one. A negative allowance or a positive observation when the allowance is zero is impossible under the null. We retain the clipped formula on these histories. If no certificate has been issued and the exhaustive maximum is tied, we abstain. This convention applies to the pairwise audit. The live comparisons in Appendix~\ref{app:serving-studies} use their stated numerical tolerances.

\subsection{Best-case cost of the betting rule}\label{app:floor}

We give the calculation behind Proposition~\ref{prop:floor}. For each threshold, the minimum is over all fixed tables of scores in $[0,1]$. The expectation is over the randomized schedule. The cache starts empty and the budget permits all the updates considered here. We stop at the first valid crossing or exact completion.

\paragraph{How many scores can the partial check save?}
Before a crossing, every candidate has at least one rival for which the wealth is below threshold. If the revealed weight in the next block is at most one half, then $L_J\le 1/2$ for that rival. All four factors at $L_J$ are at most one, so the lower bound cannot cross. With equal weights we must therefore know at least $\lfloor m/2\rfloor+1$ of the $m$ entries. At the same threshold and on the same draws, the two checks coincide until the terminal block. An early declaration can save at most $\lceil m/2\rceil-1$ distinct evaluations, even if known entries include cache hits. Exact completion may shorten the wait further for both methods. This bound compares partial and completed checks at a common threshold, without changing when the cache is inspected.

\paragraph{A sharp lower bound.}
Let $t$ be the first index with $H_t\ge T$. On an entirely new block the largest lower-bound wealth after revealing $j$ entries is
\[
 H_{t-1}+(2j/m-1)(H_t-H_{t-1}).
\]
Indeed, each previous product is at most $(1+c)^{t-1}$ and the new factor is at most $1+c(2j/m-1)$. Use the smallest $j$ that clears $T$, or $j=m$ for the full-block test. A crossing on a repeated block requires no new evaluations in that block.

Let $M=N/m$ be the number of cosets. For two candidates the block is the two orders themselves. For $n\ge3$ it is the set of rotations and reversals of the anchor. Two such blocks coincide or are disjoint. Let $p_s(k)$ be the probability of having seen $k$ distinct cosets after $s$ independent blocks. Start at $p_0(0)=1$, with impossible states assigned zero. An anchor either repeats an existing coset or introduces a new one, giving
\[
 p_{s+1}(k)=\frac{k}{M}p_s(k)
   +\frac{M-k+1}{M}p_s(k-1).
\]
Write $K$ for the number seen by block $t-1$ and $I$ for the indicator that block $t$ is new. Conditional on $K=k$, $\Prob(I=1)=1-k/M$. At least $N/2+1$ distinct evaluations are necessary for exact completion because every pairwise lead grows by at most one per new order. Thus the joint minimum is
\[
 \E\min\{N/2+1,\,mK+jI\}.
\]
To see that this is attainable, give the same candidate score one on every order and all rivals score zero. Each lead grows at its maximum rate, and every product and partial lower bound attains its upper envelope. The paths used to evaluate the minimum can be drawn in advance, even on runs where exact completion ends the audit before block $t$.

\begin{table*}[!tp]
\centering\small\setlength{\tabcolsep}{5pt}
\begin{adjustbox}{max width=\linewidth}\begin{tabular}{@{}rrrrrrrr@{}}\toprule
Choices & Threshold & Updates $t$ & Known $j$ & IID & Full block & Partial block & Traversal\\\midrule
2 & 40 & 7 & 2 & 1.9844 & 2.0000 & 2.0000 & 2\\
4 & 240 & 10 & 7 & 8.3189 & 12.9997 & 12.9997 & 8\\
4 & 80 & 8 & 8 & 6.9257 & 12.9977 & 12.9977 & 7\\
5 & 400 & 11 & 8 & 10.5529 & 60.4416 & 60.3564 & 10\\
5 & 100 & 9 & 7 & 8.7058 & 58.8505 & 58.3436 & 8\\
\bottomrule\end{tabular}\end{adjustbox}
\caption{Analytical minima in expected distinct evaluations for $A=n$ and $\delta=0.05$. The columns $t$ and $j$ describe the earliest statistical crossing for an independently anchored block and the number of known orders needed in a new crossing block. Exact completion can occur earlier. These are best-case values over score tables, independent of the benchmark replays.}\label{tab:min-cost}
\end{table*}

\paragraph{Individual updates.}
For IID requests the same table attains the minimum. The distinct count is the smaller of $N/2+1$ and the number of distinct orders in $t$ draws. We use the same recurrence with $M=N$ and $m=j=1$. For traversal the first $s-1$ observations of one put the smallest possible null bound at $(N/2-s+1)/(N-s+1)$ through update $N/2$. Taking $X_s=1$ maximizes the next factor at that bound. We compare the first crossing with $N/2+1$ and use the earlier stop. Table~\ref{tab:min-cost} gives the resulting costs. At four choices, exact completion on the extremal table occurs no later than the fifth new score of a second distinct coset. A partial check needing seven or eight cannot improve that minimum.

\paragraph{Checking the calculation.}
The script \texttt{verify\_costs.py} evaluates the recurrence with exact rational arithmetic. Its synthetic tests include a tie, a cap, repeated anchors and a path that attains the four-evaluation saving. On the latter path every order has scores $(0.944,0.014,0.014,0.014,0.014)$. The first eleven blocks use one coset and the twelfth uses another. At threshold 400 the wealth for each winning pair is about 368.06 after eleven blocks. In the next block the lower bound rises from 356.73 after five known orders to 419.18 after six. The full test uses 20 distinct orders and the partial check uses 16. Exact completion is impossible with so few distinct orders. This constructed path establishes attainability and says nothing about how often it occurs on real questions.

\subsection{Empirical Bernstein implementation}\label{app:eb-spec}
For each candidate we constructed the predictable plug-in empirical Bernstein (EB) confidence sequence of \citet{waudbysmith2024betting}. With $A$ candidates, each sequence received error allowance $\alpha=\delta/A$. We used the authors' regularized running mean and variance. In particular, if $\hat\sigma^2_{t-1}$ denotes the regularized variance before observation $t$, the betting fraction was
\[
\lambda_t=\min\!\left\{
\sqrt{\frac{2\log(2/\alpha)}
{\hat\sigma^2_{t-1}t\log(1+t)}},\,
\frac12\right\}.
\]
We intersected each interval with $[0,1]$ and all earlier intervals for the same candidate. Once any interval failed to cover its mean, the final intersection also excluded that mean. Thus we could detect any failure of coverage through the stopping time from the intervals at certification or abstention. We counted a wrong certificate only if the procedure released a candidate other than the exact winner.

\section{Choosing eight distinct orders}\label{app:orders}
We compare a uniformly drawn eight-order subset with three ways of choosing a balanced subset. The response scores and the eligible questions stay fixed across comparisons.

\subsection{Balance among immediate neighbors}\label{app:williams}

A Williams block also balances ordered pairs of immediate neighbors \citep{decisionwilliams}. We start with the sequence $(0,1,n-1,2,n-2,\ldots)$, add each label shift modulo $n$ and include reversed copies for odd $n$. A fixed budget of $2n$ calls buys two independent Williams blocks for even $n$ and one for odd $n$. For four items, 96 of the $24^2$ pairs of anchors repeat the entire first block and 480 share no order. The average number of distinct evaluations is thus $7\tfrac13$, compared with eight for $D_4$. We enumerate every possible anchor or pair of anchors for fixed-budget recovery.

\paragraph{Enumerating eight distinct orders.}
Of the $\binom{24}{8}=735{,}471$ eight-order subsets, 255 place each response in each position exactly twice. Three are dihedral cosets. Fifteen are unions of two disjoint Williams blocks, each occurring in 32 ordered anchor pairs. The two families have no sets in common. Sampling one of all 255 subsets uniformly treats each subset once. We applied every subset to the same score tables using the exclusions and tie rules below. Exact summation of the stored scores removes any dependence on the order in which the eight terms are added. Table~\ref{tab:balanced-eight} uses the exact enumeration for its distinct-order column. The numerical supplement reports the comparison with 2,000 random schedules per question.

Within each question we also tracked the difference between the scores of its exhaustive winner and runner-up. All three balanced designs estimate this margin without bias over schedules. The dihedral root mean squared error was lower than the uniform balanced error on all six judges and lower than the disjoint Williams error on four (Table~\ref{tab:balanced-residuals}). On OLMo-2-7B the dihedral margin error was larger than the Williams error despite slightly higher recovery. The residual size and which side of zero a close margin falls on give different information about ranking.

\begin{table*}[tbp]\centering\small\setlength{\tabcolsep}{3.6pt}
\begin{adjustbox}{max width=\linewidth}\begin{tabular}{@{}lrrrrrrll@{}}\toprule
Judge & $N$ & Distinct & Repeat & Disjoint & Balanced & $D_4$ & $D_4-$Disjoint & $D_4-$Balanced\\\midrule
Llama-3.2-1B & 79 & 40.2 & 54.0 & 67.3 & 67.3 & 70.5 & $+3.1\,[-2.5,+8.4]$ & $+3.2\,[-2.6,+8.6]$\\
Llama-3.2-3B & 80 & 54.6 & 79.6 & 85.2 & 83.7 & 84.6 & $-0.6\,[-5.9,+4.6]$ & $+0.9\,[-3.6,+5.3]$\\
Qwen2.5-1.5B & 79 & 48.1 & 69.6 & 79.5 & 79.6 & 82.7 & $+3.2\,[-1.5,+7.9]$ & $+3.1\,[-1.1,+7.2]$\\
Qwen2.5-7B & 79 & 71.6 & 81.2 & 87.0 & 87.1 & 89.9 & $+2.9\,[-0.3,+6.0]$ & $+2.8\,[-0.1,+5.6]$\\
OLMo-2-1B & 79 & 35.6 & 62.7 & 75.4 & 76.3 & 78.9 & $+3.5\,[-2.1,+9.1]$ & $+2.6\,[-2.8,+7.9]$\\
OLMo-2-7B & 80 & 64.0 & 78.1 & 85.7 & 84.7 & 85.8 & $+0.2\,[-4.6,+5.0]$ & $+1.1\,[-3.3,+5.4]$\\
\bottomrule\end{tabular}\end{adjustbox}
\caption{Exact recovery (\%) on the eligible MT-Bench questions. Distinct samples all eight-order subsets uniformly. Repeat and disjoint condition the two Williams anchors on using the same or different four-order blocks. Balanced samples uniformly from all 255 position-balanced sets. Differences in percentage points have simultaneous 95\% intervals across both contrasts and six judges.}\label{tab:balanced-eight}\end{table*}
\begin{table*}[tbp]\centering\small\setlength{\tabcolsep}{3.6pt}
\begin{adjustbox}{max width=\linewidth}\begin{tabular}{@{}lrrrl@{}}\toprule
Judge & $D_4$ & Disjoint Williams & Uniform balanced & Balanced $-$ distinct (pp)\\\midrule
Llama-3.2-1B & 0.01897 & 0.02381 & 0.02586 & $+27.1\,[+22.1,+32.3]$\\
Llama-3.2-3B & 0.03831 & 0.03799 & 0.04956 & $+29.0\,[+22.9,+35.3]$\\
Qwen2.5-1.5B & 0.03350 & 0.03988 & 0.04474 & $+31.5\,[+26.2,+36.9]$\\
Qwen2.5-7B & 0.10205 & 0.11418 & 0.12800 & $+15.5\,[+10.3,+21.1]$\\
OLMo-2-1B & 0.01038 & 0.01152 & 0.01042 & $+40.7\,[+36.0,+45.4]$\\
OLMo-2-7B & 0.04941 & 0.04445 & 0.05331 & $+20.7\,[+16.1,+25.5]$\\
\bottomrule\end{tabular}\end{adjustbox}
\caption{Root mean squared error in the exhaustive winner--runner-up probability margin, giving equal weight to questions and schedules. The final column is the gain in winner recovery from sampling uniformly among balanced subsets rather than among all distinct subsets. This descriptive contrast uses a separate six-judge family of simultaneous 95\% intervals.}\label{tab:balanced-residuals}\end{table*}

We exclude an exhaustive gap of at most $10^{-12}$. This removes question 107 for Llama-3.2-1B and question 131 for the two Qwen judges and OLMo-2-1B. The other judges retain all 80 questions. We break estimated ties by the first candidate index.

\section{The cost of a sequential decision}\label{app:audits}
We first compare schedules for which the available stopping rules differ. We then compare rules with identical stopping opportunities. All costs in this appendix refer to the orders actually evaluated unless we explicitly count requests.

\subsection{Reusing previously evaluated scores}\label{app:finite-cache}

An MT-Bench audit that makes 2,000 requests can encounter at most 24 different orders. Once a judge has scored an order, the evaluator can store the score vector and return it on every subsequent request. To measure how often a schedule actually needs to run the model, we next counted distinct evaluations. We also gave every method access to the same deterministic stopping rule, since even a partially filled cache may settle the outcome.

\subsubsection{How much of the table must a judge read?}

We varied the number of orders by presenting two summaries, four answers or five answers. Each task supplied 80 distinct source posts, articles or questions, selected before scoring by a common salted hash. We used human summary preferences from the TL;DR validation split \citep{stiennon2020learning}, RACE High test questions \citep{lai-etal-2017-race} and CommonsenseQA (CSQA) validation questions \citep{talmor-etal-2019-commonsenseqa}. Qwen2.5-7B-Instruct, Mistral-7B-Instruct-v0.3 and Llama-3-8B-Instruct scored the option letters in every order. We reassigned the probabilities to the corresponding answers before averaging. Among the three TL;DR panels the exact means tied on one source for Llama and on none for Qwen or Mistral. Enumeration abstains on a tie.

For a question with $N=n!$ orders, let $m$ be the number of distinct orders already scored. The other $N-m$ orders can reduce a candidate's accumulated lead over any one rival by at most $N-m$. We therefore certified the leader as soon as every lead exceeded this bound (Section~\ref{sec:finite-stopping}). We call this rule \emph{deterministic completion}. Only first visits contribute to the sums, and the rule can stop an audit partway through a block.

All four schedules in Table~\ref{tab:cached-orders} checked for completion after every new evaluation. Random enumeration visited the orders once in a uniformly random sequence and relied on completion alone. The other three schedules could also stop by the 95\% EB rule. Independent and identically distributed (IID) requests contributed an observation at every draw, including a repeated order. Williams and dihedral schedules contributed one observation per complete, independently randomized block.

For each source we replayed 32 schedules per method on the same scores, with a cap of 960 logical requests. We recorded the number of requests and distinct evaluations, abstentions, wrong certificates and agreement with the human or benchmark label. We paired sources across methods when resampling and selected the cheaper of the two balanced schedules anew in each resample. The intervals use a Bonferroni correction over nine comparisons.

\begin{table*}[!tp]\centering\small
\setlength{\tabcolsep}{3pt}\begin{adjustbox}{max width=\linewidth}\begin{tabular}{@{}llrrrrrrr@{}}\toprule
Task & Judge & IID & Williams & Dihedral & Enumerate & IID $-$ block (CI) & IID logical & Gold (\%)\\\midrule
TL;DR & Qwen & 2.00 & 2.00 & 2.00 & 2.00 & [0.00, 0.00] & 3.0 & 75.0\\
TL;DR & Mistral & 2.00 & 2.00 & 2.00 & 2.00 & [0.00, 0.00] & 3.0 & 71.2\\
TL;DR & Llama & 2.00 & 2.00 & 2.00 & 2.00 & [0.00, 0.00] & 3.0 & 71.2\\
RACE High & Qwen & 13.78 & 13.93 & 13.91 & 13.90 & [$-0.17$, $-0.09$] & 21.4 & 88.8\\
RACE High & Mistral & 14.83 & 14.96 & 14.95 & 14.94 & [$-0.17$, $-0.06$] & 25.3 & 76.2\\
RACE High & Llama & 14.98 & 15.10 & 15.09 & 15.10 & [$-0.15$, $-0.04$] & 26.2 & 81.2\\
CommonsenseQA & Qwen & 33.01 & 68.91 & 68.93 & 68.90 & [$-39.05$, $-31.99$] & 53.2 & 85.0\\
CommonsenseQA & Mistral & 47.72 & 77.23 & 77.21 & 77.20 & [$-34.17$, $-24.40$] & 89.0 & 78.8\\
CommonsenseQA & Llama & 34.88 & 71.27 & 71.26 & 71.23 & [$-39.43$, $-32.56$] & 62.2 & 72.5\\
\bottomrule\end{tabular}\end{adjustbox}
\caption{Mean distinct model evaluations, with logical requests and independent human or benchmark labels reported separately. IID minus block compares independent draws with the cheaper balanced schedule. Gold counts abstentions as incorrect. Enumeration uses a uniformly random traversal and the same deterministic early certificate.}\label{tab:cached-orders}
\end{table*}

The preregistered criterion required savings on two tasks for each of two judges, subject to limits on empirical error and differences in abstention. IID sampling met the criterion on RACE High and CommonsenseQA for all three judges. On RACE High the mean difference from the cheaper balanced schedule was less than two tenths of an evaluation. On CommonsenseQA even the interval endpoint nearest zero implied a saving of more than 24 evaluations on each judge. The two-summary task offered essentially no room for savings. The practical difference thus depends on the number of possible orders and the margins between answers.

\subsubsection{Separating release time, averaging and balance}\label{app:timing-controls}

On CommonsenseQA the balanced schedules needed about as many distinct evaluations as enumeration with deterministic completion. To find out why, we first asked when the EB rule could possibly stop. For five answers, $\alpha=0.05/5$. The EB radius includes the nonnegative contribution
\[
  \frac{\log(2/\alpha)}{\sum_{j=1}^t \lambda_j}
  \ \ge\ \frac{2\log(200)}{t},
\]
since each betting fraction is at most $1/2$. Through $t=21$ observations the lower bound exceeds $1/2$. Each new interval is centered in $[0,1]$, so all clipped intervals and their running intersections still contain $1/2$. Separation thus requires at least 22 observations. For a block of size ten this means at least 220 requests. There are only 120 distinct orders, but independently randomized blocks can revisit them.

To separate the cost of waiting from that of averaging, we paired five rules by question and schedule identifier (Table~\ref{tab:timing-ledger}). Rules A and B used the same independent scores and running intersections. A released the decision as soon as the intervals separated. B recorded the first separation and waited until the next multiple of ten requests unless deterministic completion intervened. It therefore used at most nine extra requests on any run, hence at most nine extra evaluations. C updated the intervals with the mean of each group of ten scores on the same stream. D and W replaced each group with an independently randomized dihedral or Williams block, respectively. All five rules retained the same completion check.

\begin{table*}[!tp]\centering\footnotesize\setlength{\tabcolsep}{4pt}
\begin{adjustbox}{max width=\linewidth}\begin{tabular}{@{}llrrrrrrrr@{}}\toprule
Judge & Arm & Distinct & Logical & Duplicates & Observations & Completion & Statistical & Cap & Wrong\\\midrule
Qwen2.5-7B & A & 33.01 & 53.22 & 20.21 & 53.22 & 221 & 2339 & 0 & 0\\
Qwen2.5-7B & B & 37.81 & 59.40 & 21.58 & 59.40 & 226 & 2334 & 0 & 0\\
Qwen2.5-7B & C & 68.87 & 112.24 & 43.37 & 10.77 & 2560 & 0 & 0 & 0\\
Qwen2.5-7B & D & 68.93 & 116.04 & 47.12 & 11.36 & 2560 & 0 & 0 & 0\\
Qwen2.5-7B & W & 68.91 & 113.61 & 44.70 & 11.12 & 2559 & 0 & 1 & 0\\
Mistral-7B & A & 47.72 & 88.97 & 41.25 & 88.97 & 529 & 2031 & 0 & 0\\
Mistral-7B & B & 51.20 & 93.71 & 42.50 & 93.71 & 535 & 2025 & 0 & 0\\
Mistral-7B & C & 77.23 & 140.99 & 63.76 & 13.64 & 2560 & 0 & 0 & 0\\
Mistral-7B & D & 77.21 & 140.37 & 63.16 & 13.71 & 2560 & 0 & 0 & 0\\
Mistral-7B & W & 77.23 & 139.79 & 62.56 & 13.65 & 2559 & 0 & 1 & 0\\
Llama-3-8B & A & 34.88 & 62.17 & 27.29 & 62.17 & 206 & 2352 & 2 & 0\\
Llama-3-8B & B & 39.44 & 68.08 & 28.64 & 68.08 & 209 & 2349 & 2 & 0\\
Llama-3-8B & C & 71.21 & 124.37 & 53.16 & 11.98 & 2558 & 0 & 2 & 0\\
Llama-3-8B & D & 71.26 & 122.70 & 51.44 & 11.99 & 2558 & 0 & 2 & 0\\
Llama-3-8B & W & 71.27 & 122.36 & 51.09 & 11.96 & 2558 & 1 & 1 & 0\\
\bottomrule\end{tabular}\end{adjustbox}
\caption{Five-choice CommonsenseQA with EB intervals. The first four numeric columns are means per replay. Duplicates are requests answered from the cache. Observations count individual draws for A and B and complete blocks for C, D and W. The remaining columns count stops and incorrect certificates among 2,560 replays per judge and arm. Every cap is an abstention. A--D are defined in Section~\ref{sec:exp-setup} and W uses independently shifted Williams blocks.}\label{tab:timing-ledger}
\end{table*}

For each replay we recorded the source, cache counts and earliest possible stopping time. All tables had unique winners, so every abstention in these 38,400 replays arose from the request cap. No rule released a wrong certificate. The stopping counts show what changed when we averaged the scores. For Qwen, B still stopped on statistical evidence in 2,334 of 2,560 replays. C stopped this way in none, even though it saw the same stream of orders. As Table~\ref{tab:timing-controls} shows, changing the order design after aggregation had little further effect.

\paragraph{Pairwise betting at two block sizes.}
For a pair of candidates, average $X=(1+f_a-f_b)/2$ within each independently anchored block before multiplying the four wealth processes of Proposition~\ref{prop:finite-winner}. Under the null, the conditional expectation of that block mean given the history at the preceding boundary is at most $1/2$. All reported bets used the all-pairs cutoff $T_0=A(A-1)/\delta$. A single wealth update per completed block therefore uses $h=1/2$. Cache hits still count on IID streams. The finite-population update in Equation~\eqref{eq:finite-null} applies only when sampling individual orders without replacement. Exact completion at an intermediate visit can only add a correct stop.

On the same 80 stems and 32 schedules per stem, Table~\ref{tab:matched-betting} changes the release clock, the unit entering the test and the orders in that unit. The delayed arm stores a valid decision until the next boundary unless exact completion settles the comparison earlier. Independent Williams blocks supply an eighth, descriptive arm. We average schedules within stems and use 50,000 paired question resamples across the three judges, with the same resamples across widths and contrasts. At a budget of 40 requests, Table~\ref{tab:forty-request} computes the leading answer even for schedules that could already have stopped. A sampled tie within $10^{-12}$ earns zero recovery credit in this diagnostic.

\begin{table*}[tbp]\centering\small\setlength{\tabcolsep}{3.6pt}
\setlength{\tabcolsep}{2.1pt}\begin{adjustbox}{max width=\linewidth}\begin{tabular}{@{}lrrrrrlll@{}}\toprule
Judge & $m$ & A & B & C & S & B$-$A (wait) & C$-$B (mean) & S$-$C (design)\\\midrule
Qwen2.5-7B & 2 & 23.56 & 24.22 & 31.82 & 30.37 & $+0.66\,[+0.55,+0.76]$ & $+7.60\,[+6.52,+8.46]$ & $-1.45\,[-2.96,-0.35]$\\
 & 10 & 23.56 & 29.69 & 68.87 & 68.44 & $+6.12\,[+5.18,+6.93]$ & $+39.18\,[+34.75,+42.60]$ & $-0.43\,[-0.60,-0.24]$\\
Mistral-7B & 2 & 39.23 & 39.70 & 45.78 & 42.02 & $+0.47\,[+0.36,+0.58]$ & $+6.08\,[+4.82,+7.26]$ & $-3.76\,[-6.59,-1.40]$\\
 & 10 & 39.23 & 43.69 & 77.23 & 76.79 & $+4.46\,[+3.45,+5.47]$ & $+33.54\,[+27.65,+38.86]$ & $-0.44\,[-0.63,-0.25]$\\
Llama-3-8B & 2 & 23.91 & 24.52 & 33.25 & 31.72 & $+0.61\,[+0.50,+0.71]$ & $+8.73\,[+7.69,+9.65]$ & $-1.53\,[-3.41,-0.26]$\\
 & 10 & 23.91 & 29.76 & 71.21 & 70.81 & $+5.85\,[+4.93,+6.69]$ & $+41.45\,[+36.60,+45.26]$ & $-0.40\,[-0.60,-0.23]$\\
\bottomrule\end{tabular}\end{adjustbox}
\caption{Mean distinct evaluations before a decision or the request cap. A releases individual IID bets immediately. B delays that release to the next $m$-call boundary. C bets on independent $m$-score means. S bets on reversal pairs at $m=2$ or dihedral blocks at $m=10$. All arms check deterministic completion after each new score. Differences use paired 95\% intervals adjusted across 24 contrasts. The adjustment includes S minus A for each judge and width. Betting used $T_0=400$.}\label{tab:matched-betting}\end{table*}
\begin{table*}[tbp]\centering\small\setlength{\tabcolsep}{3.6pt}
\begin{adjustbox}{max width=\linewidth}\begin{tabular}{@{}llrrrrrr@{}}\toprule
Judge & Schedule & Distinct at 40 & Recovery (\%) & Certified by 40 (\%) & Statistical & Completion & Capped\\\midrule
Qwen2.5-7B & IID & 34.12 & 98.32 & 83.83 & 2360 & 200 & 0\\
 & $D_5$ & 35.24 & 98.75 & 0.00 & 363 & 2197 & 0\\
Mistral-7B & IID & 34.12 & 96.21 & 65.04 & 2093 & 467 & 0\\
 & $D_5$ & 35.24 & 98.59 & 0.00 & 265 & 2295 & 0\\
Llama-3-8B & IID & 34.12 & 97.70 & 85.12 & 2366 & 192 & 2\\
 & $D_5$ & 35.24 & 98.67 & 0.00 & 336 & 2222 & 2\\
\bottomrule\end{tabular}\end{adjustbox}
\caption{Five-choice CommonsenseQA. The first three numeric columns refer to 40 logical requests, using all 40 scores for fixed-budget recovery and counting valid early stopping separately. The last three columns count final outcomes over 2,560 replays per judge and arm at the 960-request cap. Across all eight arms and 61,440 replays every issued certificate matched the exhaustive winner. Betting used $T_0=400$.}\label{tab:forty-request}\end{table*}

\subsubsection{Sampling with and without replacement}\label{sec:wor-bet}

The deterministic enumeration baseline could stop early only by completion. To isolate the effect of repeated orders, we let both samplers use the same 5\% error allowance after every request.

We fixed the pairwise betting rule of Proposition~\ref{prop:finite-winner} with threshold $T_0=A(A-1)/\delta$ before replaying the samplers with new seeds on the same tables. Both rules checked deterministic completion and tested each candidate against each rival. Under the null that a candidate's mean is no greater than its rival's, the conditional expected score difference after rescaling to $[0,1]$ is at most $1/2$ for sampling with replacement. For a random traversal without replacement, Equation~\eqref{eq:finite-null} updates this bound to reflect the scores still available. We generated the traversal by keeping only the first occurrence of each order in the IID stream. The samplers thus encountered new orders in the same sequence, but a repeat could change the evidence available to the IID rule.

\begin{table}[!tbp]\centering\small
\setlength{\tabcolsep}{3.7pt}\begin{adjustbox}{max width=\linewidth}\begin{tabular}{@{}llrrl@{}}\toprule
Task & Judge & With & Without & Paired difference\\\midrule
TL;DR & Qwen & 1.99 & 2.00 & $[-0.021,-0.008]$\\
TL;DR & Mistral & 1.99 & 2.00 & $[-0.020,-0.008]$\\
TL;DR & Llama & 1.99 & 2.00 & $[-0.011,-0.002]$\\
RACE & Qwen & 9.91 & 9.56 & $[0.270,0.453]$\\
RACE & Mistral & 11.67 & 11.27 & $[0.291,0.515]$\\
RACE & Llama & 11.68 & 11.26 & $[0.300,0.546]$\\
CSQA & Qwen & 23.33 & 21.97 & $[0.649,2.232]$\\
CSQA & Mistral & 38.95 & 36.10 & $[1.797,4.050]$\\
CSQA & Llama & 24.17 & 23.03 & $[0.501,1.977]$\\
\bottomrule\end{tabular}\end{adjustbox}
\caption{Mean distinct evaluations under matched statistical stopping. The interval gives the cost with replacement minus the cost without replacement. We take paired differences before rounding. Intervals adjust jointly across nine comparisons. Betting used $T_0=A(A-1)/\delta$.}\label{tab:finite-traversal}
\end{table}

On CommonsenseQA, traversal saved 1.14--2.85 distinct evaluations, and all three adjusted intervals excluded zero (Table~\ref{tab:finite-traversal}). This difference is much smaller than the gap between IID updates and balanced block means. Table~\ref{tab:stopping-summary} puts both comparisons on the same scale.

The direction reversed on TL;DR. Traversal always read both orders. Sampling with replacement sometimes drew one order often enough to certify a preference without seeing the other. Of 7,680 replays, 85 stopped after one distinct evaluation and 15 of those certificates were wrong. The 5\% guarantee applies before sampling. It need not hold conditional on stopping with a single order in the cache. The records identify the test units, schedules, abstentions and errors separately from the evaluation counts.

\begin{table*}[!tp]\centering\small
\setlength{\tabcolsep}{7pt}
\begin{adjustbox}{max width=\linewidth}\begin{tabular}{@{}lrrrrr@{}}\toprule
& &\multicolumn{2}{c}{Empirical Bernstein}&\multicolumn{2}{c}{Pairwise betting}\\
\cmidrule(lr){3-4}\cmidrule(l){5-6}
Task & Completion alone & IID & Balanced block & With replacement & Unseen orders\\\midrule
TL;DR & 2.0 & 2.0 & 2.0 & 1.99 & 2.00\\
RACE & 13.9--15.1 & 13.8--15.0 & 13.9--15.1 & 9.9--11.7 & 9.6--11.3\\
CSQA & 68.9--77.2 & 33.0--47.7 & 68.9--77.2 & 23.3--38.9 & 22.0--36.1\\
\bottomrule\end{tabular}\end{adjustbox}
\caption{Mean distinct evaluations to certify a winner, shown as ranges across Qwen-7B, Mistral-7B, and Llama-8B. Each task supplies 80 sources. Balanced block is the cheaper of Williams and $D_n$ per judge. The last two columns compare sampling with replacement to random traversal under identical betting and completion rules. Per-judge paired differences appear in Tables~\ref{tab:cached-orders} and~\ref{tab:finite-traversal}. Betting used $T_0=A(A-1)/\delta$.}
\label{tab:stopping-summary}
\end{table*}

\subsection{Certification with sixteen demonstrations}\label{app:n16-cert}

We use 16 BoolQ demonstrations. Each question admits $16!=20{,}922{,}789{,}888{,}000$ orders. We know its correct answer from the dataset, but we cannot afford to obtain the model's preferred answer by enumeration. We therefore record separately how often a procedure certifies an answer and how many of its certified answers are correct.

\paragraph{What can 128 calls establish?}
For the 100 questions in the 128-request study we counted each stored order once in the schedule for which it was drawn. Independent uniform orders provided up to 128 observations per question. A randomly shifted dihedral block $D_{16}$ used 32 calls to produce one observation, the mean over its orders. On Qwen2.5-7B the independent procedure certified 98 answers, 85 of which agreed with BoolQ. With four blocks, every judge abstained on every question (Table~\ref{tab:archived-sixteen}).

\begin{table*}[!tp]\centering\small
\setlength{\tabcolsep}{3pt}\begin{adjustbox}{max width=\linewidth}\begin{tabular}{@{}lrrrrr@{}}\toprule
Checkpoint & IID cert. & IID gold & IID calls & $D_{16}$ cert. & $D_{16}$ calls\\\midrule
Llama-3.2-1B & 76 & 61 & 65.4 & 0 & 128.0\\
Llama-3.2-3B & 95 & 78 & 30.3 & 0 & 128.0\\
OLMo-2-1B & 93 & 70 & 39.1 & 0 & 128.0\\
OLMo-2-7B & 97 & 82 & 25.5 & 0 & 128.0\\
Qwen2.5-1.5B & 92 & 75 & 35.0 & 0 & 128.0\\
Qwen2.5-7B & 98 & 85 & 22.1 & 0 & 128.0\\
\bottomrule\end{tabular}\end{adjustbox}
\caption{BoolQ with 16 demonstrations and 100 questions per checkpoint. Cert. counts released answers and gold counts those that were correct. Calls are means over all questions, with 128 for an abstention. Each $D_{16}$ block contributes one independent observation.}\label{tab:archived-sixteen}
\end{table*}

The absence of certificates for $D_{16}$ follows from the stopping rule itself. Each of the two answers receives an error allowance of $0.05/2=0.025$. Since the betting fractions in the empirical Bernstein rule are at most $1/2$, their sum after four updates is at most two. The radius at every one of these updates is at least $\log(2/.025)/2=\log(80)/2$, which exceeds one. Even if every block had assigned probability one to the same answer, the two intervals would still overlap.

There is a second limit for a rule that observes only the means in Section~\ref{sec:margin}. The distinct 32-order sets obtained by applying $D_{16}$ to all anchors partition $S_{16}$ into an even number of equally likely blocks. Assign scores $(1,0)$ to all orders in half the blocks and $(0,1)$ to the other half. Both candidates then have mean $1/2$. A score-only procedure that invariably certified the first candidate on four $(1,0)$ observations would therefore err with probability at least $1/16$ on that table. A randomized level-$0.05$ rule may certify with conditional probability at most $0.05/(1/16)=0.8$ on that path. This argument concerns what four independent block means alone can guarantee.

\section{Comparing the judge with people}\label{app:comparisons}
The exhaustive judge supplies a reference for recovery. The same responses can be evaluated against a separate reference supplied by a dataset, a voter or an expert.

\subsection{When does recovering the model's preference help a reader?}\label{app:matched-comparison}

\paragraph{Candidate coverage.}\label{app:gold-coverage}
On the smaller lists we can calculate the winner over all orders and evaluate it against an external judgment. For BoolQ the external judgment is the yes/no label. For HotpotQA we use the official normalized exact match with the reference answer. Only 44\% of the fixed HotpotQA candidate lists contain that answer. This sets an upper limit on exact match for any order schedule. On MT-Bench the external judgment is a vote between two of the four responses. We can therefore score an estimated preference against both a person and the model on the same pair.

\paragraph{A common comparison across tasks.}
We held the scores and annotations fixed for each model and question. For a list of $n$ items, we compared a single presentation, $2n$ independent uniform orders, a Williams design and a dihedral design $D_n$ of the same cost, and the full average over all $n!$ orders. Williams used one $2n$-order block for odd $n$ and two independently shifted $n$-order blocks for even $n$. We computed the expectations for a single order and a dihedral block by enumerating their shifts. For the independent average we drew 2,000 schedules of $2n$ orders.

On MT-Bench we also evaluated PriDe, which estimates a prior over answer letters by averaging over the responses occupying each slot. Four cyclic shifts of the responses to each of the first four questions supplied the 16 calls used to estimate this prior. We excluded those questions for every method. The full set of 80 questions had 710 pairwise votes, including 232 ties. Removing the calibration questions left 457 strict votes, each expressing a preference for one of two responses, on 76 questions.

We gave a tied model comparison half credit, averaged over schedules and strict votes within each question, and weighted the questions equally. Holding prompts and checkpoints fixed, we resampled complete questions within a setting, preserving the pairing of methods. Table~\ref{tab:external-outcomes} adjusts the intervals for dihedral minus independent sampling jointly over the 30 settings. The six comparisons with a single PriDe-corrected presentation form a separate family (Table~\ref{tab:external-pride}). The first two numerical columns of that table give equal weight to each vote, whereas the estimated improvement gives equal weight to each question. The distinction matters for Qwen2.5-1.5B. The dihedral design trails PriDe by 0.4 points when we weight votes equally and leads by 1.5 points when we weight questions equally.

\begin{table*}[!tp]\centering\footnotesize
\setlength{\tabcolsep}{3pt}\begin{adjustbox}{max width=\linewidth}\begin{tabular}{@{}lrrrrrrrrrr@{}}\toprule
Model & Task & $q$ & Single & Rand. & PriDe & Will. & $D_n$ & All & $\Delta$ & Joint CI\\\midrule
Llama-3.2-1B & BQ $4$ & 100 & 67.5 & 69.1 & -- & 69.6 & 69.3 & 70.0 & +0.2 & [$-1.9$, 2.6]\\
Llama-3.2-3B & BQ $4$ & 100 & 81.8 & 82.8 & -- & 83.6 & 83.7 & 84.0 & +0.9 & [0.0, 2.6]\\
OLMo-2-1B & BQ $4$ & 100 & 73.3 & 74.3 & -- & 73.7 & 73.7 & 73.0 & $-0.6$ & [$-2.7$, 0.6]\\
OLMo-2-7B & BQ $4$ & 100 & 83.7 & 84.1 & -- & 84.0 & 84.3 & 84.0 & +0.2 & [$-1.6$, 2.3]\\
Qwen2.5-1.5B & BQ $4$ & 100 & 77.7 & 77.3 & -- & 77.0 & 77.0 & 77.0 & $-0.3$ & [$-1.1$, 0.1]\\
Qwen2.5-7B & BQ $4$ & 100 & 86.7 & 86.5 & -- & 86.3 & 86.0 & 86.0 & $-0.5$ & [$-2.2$, 0.0]\\
Llama-3.2-1B & BQ $5$ & 100 & 67.4 & 66.4 & -- & 65.2 & 65.5 & 65.0 & $-0.9$ & [$-2.7$, 0.6]\\
Llama-3.2-3B & BQ $5$ & 100 & 82.4 & 83.7 & -- & 84.0 & 84.0 & 84.0 & +0.3 & [0.0, 1.0]\\
OLMo-2-1B & BQ $5$ & 100 & 73.2 & 74.0 & -- & 75.0 & 74.9 & 75.0 & +1.0 & [$-0.1$, 2.9]\\
OLMo-2-7B & BQ $5$ & 100 & 82.9 & 83.1 & -- & 83.0 & 83.0 & 83.0 & $-0.1$ & [$-0.2$, 0.0]\\
Qwen2.5-1.5B & BQ $5$ & 100 & 77.7 & 78.7 & -- & 79.0 & 79.1 & 79.0 & +0.4 & [$-1.4$, 2.1]\\
Qwen2.5-7B & BQ $5$ & 100 & 86.5 & 86.2 & -- & 86.0 & 86.0 & 86.0 & $-0.2$ & [$-1.0$, 0.0]\\
Llama-3.2-1B & BQ $6$ & 60 & 67.8 & 68.0 & -- & 69.5 & 68.8 & 70.0 & +0.8 & [$-0.3$, 2.8]\\
Llama-3.2-3B & BQ $6$ & 60 & 83.0 & 83.3 & -- & 83.3 & 83.3 & 83.3 & +0.0 & [$-0.0$, 0.2]\\
OLMo-2-1B & BQ $6$ & 60 & 78.7 & 79.9 & -- & 80.0 & 80.0 & 80.0 & +0.1 & [$-1.4$, 1.4]\\
OLMo-2-7B & BQ $6$ & 60 & 84.1 & 84.5 & -- & 84.7 & 84.7 & 85.0 & +0.3 & [$-0.8$, 2.2]\\
Qwen2.5-1.5B & BQ $6$ & 60 & 77.1 & 78.0 & -- & 78.3 & 78.3 & 78.3 & +0.3 & [$-0.2$, 1.6]\\
Qwen2.5-7B & BQ $6$ & 60 & 89.6 & 90.0 & -- & 90.0 & 90.0 & 90.0 & +0.0 & [$-0.0$, 0.1]\\
Llama-3.2-1B & HP $5$ & 100 & 28.3 & 29.5 & -- & 29.1 & 28.9 & 28.0 & $-0.6$ & [$-2.3$, 0.8]\\
Llama-3.2-3B & HP $5$ & 100 & 35.1 & 36.0 & -- & 36.0 & 36.0 & 36.0 & $-0.0$ & [$-0.1$, 0.0]\\
OLMo-2-1B & HP $5$ & 100 & 29.6 & 30.5 & -- & 30.2 & 30.6 & 30.0 & +0.1 & [$-0.6$, 0.8]\\
OLMo-2-7B & HP $5$ & 100 & 33.9 & 36.0 & -- & 36.0 & 36.2 & 36.0 & +0.1 & [$-0.1$, 0.5]\\
Qwen2.5-1.5B & HP $5$ & 100 & 34.9 & 36.0 & -- & 36.0 & 36.1 & 36.0 & +0.1 & [$-0.3$, 0.5]\\
Qwen2.5-7B & HP $5$ & 100 & 36.5 & 37.0 & -- & 37.0 & 37.0 & 37.0 & $-0.0$ & [$-0.2$, 0.1]\\
Llama-3.2-1B & MT $4$ & 76 & 51.1 & 52.5 & 51.2 & 55.0 & 55.2 & 57.8 & +2.7 & [$-4.2$, 9.5]\\
Llama-3.2-3B & MT $4$ & 76 & 54.8 & 58.0 & 55.6 & 63.5 & 63.8 & 62.9 & +5.8 & [0.6, 10.9]\\
OLMo-2-1B & MT $4$ & 76 & 50.2 & 50.9 & 49.6 & 52.5 & 51.8 & 53.4 & +1.0 & [$-5.3$, 7.1]\\
OLMo-2-7B & MT $4$ & 76 & 52.6 & 55.3 & 53.1 & 56.9 & 56.5 & 56.9 & +1.3 & [$-3.0$, 5.4]\\
Qwen2.5-1.5B & MT $4$ & 76 & 51.7 & 52.9 & 52.7 & 54.7 & 54.2 & 55.7 & +1.3 & [$-4.3$, 7.0]\\
Qwen2.5-7B & MT $4$ & 76 & 62.1 & 64.0 & 62.8 & 64.3 & 64.3 & 66.2 & +0.2 & [$-4.2$, 4.0]\\
\bottomrule\end{tabular}\end{adjustbox}
\caption{External outcomes in percent. The number following each task is the list size $n$, and $q$ counts questions. The All column reports the decision obtained by averaging scores over all $n!$ orders. BQ is BoolQ accuracy, HP is HotpotQA exact match and MT is question-weighted human vote agreement. $\Delta$ is dihedral minus random at $2n$ calls in percentage points. The 30 paired intervals resample questions.}\label{tab:external-outcomes}
\end{table*}

\begin{table*}[!tp]\centering\small
\setlength{\tabcolsep}{3pt}\begin{adjustbox}{max width=\linewidth}\begin{tabular}{@{}lrrrr@{}}\toprule
Judge & PriDe micro & $D_4$ micro & Macro $\Delta$ & Joint CI\\\midrule
Llama-3.2-1B & 51.5 & 56.5 & +4.0 & [$-2.9$, 11.0]\\
Llama-3.2-3B & 55.6 & 62.9 & +8.2 & [3.2, 13.2]\\
OLMo-2-1B & 49.7 & 50.1 & +2.2 & [$-4.2$, 8.5]\\
OLMo-2-7B & 53.4 & 57.0 & +3.4 & [$-1.9$, 9.2]\\
Qwen2.5-1.5B & 53.2 & 52.8 & +1.5 & [$-3.9$, 7.4]\\
Qwen2.5-7B & 63.0 & 65.6 & +1.5 & [$-2.6$, 5.2]\\
\bottomrule\end{tabular}\end{adjustbox}
\caption{Vote-weighted (micro) agreement and paired question-weighted (macro) improvement over PriDe. The six intervals share a family. The prior cost is 16 separate calls.}\label{tab:external-pride}
\end{table*}

At $2n$ calls the largest absolute change in accuracy from balancing was one percentage point on BoolQ and 0.6 points on HotpotQA. On MT-Bench the change in agreement with people ranged from $+0.2$ to $+5.8$ points. Only the interval for Llama-3.2-3B excluded zero. On the same 76 questions, the gains over independent sampling in recovering the model's first choice ranged from 20.3 to 45.0 points (Table~\ref{tab:judge-target-difference}). This comparison resolves an exhaustive tie in favor of the first candidate index.

\begin{table}[!tbp]\centering\footnotesize
\setlength{\tabcolsep}{3pt}\begin{adjustbox}{max width=\linewidth}\begin{tabular}{@{}lrrrr@{}}\toprule
& \multicolumn{2}{c}{Recovery} & \multicolumn{2}{c}{Human agreement}\\
\cmidrule(lr){2-3}\cmidrule(l){4-5}
Judge & $D_4$ & All 24 & $D_4$ & All 24\\\midrule
Llama-3.2-1B & +32.0 & +61.8 & +2.7 & +5.3\\
Llama-3.2-3B & +32.6 & +47.5 & +5.8 & +4.8\\
OLMo-2-1B & +45.0 & +65.7 & +1.0 & +2.5\\
OLMo-2-7B & +25.5 & +39.6 & +1.3 & +1.6\\
Qwen2.5-1.5B & +36.8 & +54.8 & +1.3 & +2.8\\
Qwen2.5-7B & +20.3 & +30.6 & +0.2 & +2.2\\
\bottomrule\end{tabular}\end{adjustbox}\caption{Changes in percentage points from eight random orders, on the same 76 MT-Bench questions. The full-order recovery is one by definition. We subtract unrounded question-weighted means and retain the same human votes in every arm.}\label{tab:judge-target-difference}
\end{table}

\paragraph{Two targets for the same pair.}
Choosing a winner from four responses is a different task from ranking a pair. To remove that difference, we restricted attention to questions with a unique exhaustive winner and votes on pairs that the exhaustive judge ranked strictly. We omitted question 107 and its one vote for Llama-3.2-1B, and question 131 and its three votes for both Qwen judges and OLMo-2-1B. No remaining pair tied under the exhaustive judge. Llama-3.2-3B and OLMo-2-7B retained all 76 questions and 457 votes. The independent draws here use the seeds for the vote comparison, which differ from those in the 80-question recovery study. On this restricted sample the gain in first-place recovery was 20.26--45.54 points.

For the pairwise comparison in Figure~\ref{fig:two-effects}, each vote receives the same weight under the two targets. Consider a vote on which the exhaustive judge and the voter preferred opposite responses. Any gain in the frequency with which an eight-order schedule recovers the judge's preference reduces agreement with that voter by exactly the same amount. This holds even for a tied estimate, since it receives half credit under both targets.

Let $G_+$ and $G_-$ be the contributions to the gain in agreement with the exhaustive judge from votes on which the judge and voter agreed and disagreed, respectively. Each contribution includes the weights of its votes in the full sample. The gains from replacing eight independent orders by $D_4$ are therefore
\[
  G_{\rm judge}=G_+ + G_-,
  \qquad
  G_{\rm human}=G_+ - G_-.
\]
For Qwen2.5-7B the contributions were 5.99 and 5.87 points. Their sum gives a gain of 11.86 points in agreement with the exhaustive judge, while their difference gives a gain of only 0.12 points in agreement with readers. The difference between the two gains was positive for every judge after accounting for all six paired comparisons (Table~\ref{tab:paired-decomp}).

\begin{table*}[!tp]\centering\footnotesize\setlength{\tabcolsep}{3pt}
\begin{adjustbox}{max width=\linewidth}\begin{tabular}{@{}lrrrrrrrl@{}}\toprule
& & & &\multicolumn{2}{c}{Contribution to judge gain}&\multicolumn{2}{c}{Total gain}& Paired difference\\
Judge & Qs. & Votes & Agree (\%) & Agree & Disagree & Judge & Human & Judge $-$ human [95\% CI]\\\midrule
Llama-3.2-1B & 75 & 456 & 58.6 & +13.22 & +10.21 & 23.43 & 3.02 & 20.41 [14.51, 26.77]\\
Llama-3.2-3B & 76 & 457 & 62.9 & +13.83 & +8.08 & 21.91 & 5.76 & 16.16 [10.69, 22.03]\\
Qwen2.5-1.5B & 75 & 454 & 55.1 & +11.27 & +10.58 & 21.85 & 0.69 & 21.16 [15.49, 27.13]\\
Qwen2.5-7B & 75 & 454 & 65.7 & +5.99 & +5.87 & 11.86 & 0.12 & 11.75 [6.51, 18.13]\\
OLMo-2-1B & 75 & 454 & 52.8 & +14.51 & +13.31 & 27.82 & 1.20 & 26.61 [19.80, 33.59]\\
OLMo-2-7B & 76 & 457 & 56.9 & +8.14 & +6.86 & 15.01 & 1.28 & 13.72 [8.91, 18.97]\\
\bottomrule\end{tabular}\end{adjustbox}
\caption{Eight dihedral versus eight IID orders. Agree denotes concordance of the exhaustive judge with a human vote. The agree/disagree contributions already include each subgroup's question-normalized weight and sum to the judge gain. Their difference gives the human gain. Gains and intervals are percentage points. Intervals are adjusted over six paired contrasts.}\label{tab:paired-decomp}
\end{table*}

\paragraph{Allowing PriDe eight presentations.}
The comparison with independent orders fixes the number of calls. The single-call PriDe baseline uses one test presentation after calibration. We retained the same 16 calibration calls and gave each method eight presentations per test question. For each order we divided the four displayed probabilities by their corresponding prior probabilities, renormalized them and mapped them back to the identities of the responses before averaging. The raw and corrected independent averages used the same 2,000 schedules per question. For both dihedral averages we enumerated every shift.

\begin{table*}[!tp]\centering\small
\caption{Human pairwise agreement (\%) on the same 76 MT-Bench questions and 457 strict human comparisons at eight test calls. Corrected methods also use the common 16-call calibration sample. The final two columns compare uncorrected dihedral with eight prior-corrected independent orders in percentage points. We resampled 76 questions jointly within judge 50,000 times and applied a Bonferroni correction over six judges.}\label{tab:equal-pride}
\begin{adjustbox}{max width=\linewidth}\begin{tabular}{@{}lrrrrrr@{}}\toprule
Judge & Random & PriDe + random & $D_4$ & PriDe + $D_4$ & Difference & Joint 95\% CI\\\midrule
Llama-3.2-1B & 52.52 & 53.84 & 55.21 & 57.65 & +1.37 & [$-4.34$,+7.15]\\
Llama-3.2-3B & 58.04 & 60.62 & 63.80 & 62.02 & +3.17 & [$-0.12$,+6.72]\\
Qwen2.5-1.5B & 52.93 & 54.47 & 54.20 & 55.04 & $-0.27$ & [$-4.47$,+3.90]\\
Qwen2.5-7B & 64.01 & 64.54 & 64.26 & 64.47 & $-0.28$ & [$-3.45$,+2.78]\\
OLMo-2-1B & 50.87 & 50.29 & 51.84 & 51.89 & +1.55 & [$-3.24$,+6.56]\\
OLMo-2-7B & 55.26 & 55.00 & 56.54 & 57.22 & +1.53 & [$-2.22$,+5.50]\\
\bottomrule\end{tabular}\end{adjustbox}
\end{table*}

On the 76 test questions, the difference in human agreement between uncorrected $D_4$ and eight corrected independent orders ranged from $-0.3$ to $+3.2$ points. All six adjusted intervals included zero (Table~\ref{tab:equal-pride}). Even a close comparison of pairwise preferences leaves open how readers would rate the single response that the judge selects. SummEval supplies the individual ratings needed to answer this question.

\subsection{Generating reasons before a four-way verdict}\label{app:rationale}

With four summaries per article we can measure both expert agreement and recovery. We let the judge generate a comparison for each presentation before giving its verdict. The comparison itself can change with the order.

We selected 48 SummEval articles and four distinct summaries per article by a fixed hash, without consulting expert ratings. The articles may overlap those in the other SummEval studies. We averaged the expert ratings for consistency, relevance, coherence and fluency. For duplicate summary texts we averaged their ratings. For each of the 24 orders we showed Qwen2.5-14B-Instruct (revision \texttt{cf98f3b3}) up to 420 article tokens and 96 tokens per summary on one NVIDIA L40S.

In the first turn we asked for a short rationale, a one-sentence comparison of the best summary with its closest competitor. The model decoded greedily for up to 48 tokens. A second turn asked for the verdict. We normalized the probabilities of the four answer letters, including their single-token forms with a leading space, conditional on the comparison generated for that order. We retained every verdict on the first attempt. All 1,152 presentations produced a nonempty comparison, and the median number of distinct comparisons per article was 23.5 out of 24.

Despite this variation, the judge had a unique exhaustive winner on every article. The additive position effect accounted for a median of 59.9\% of the variance in the score of that winner. Each balanced schedule in Table~\ref{tab:rationale} cancels this component for every shift. To measure how often this changes the decision, we evaluated every shift of $D_4$ and every pair of independent shifts of the four rotations $C_4$ or the four Williams orders. For independent sampling we averaged 10,000 draws of eight orders per article. If $k$ candidates tied for first, the schedule received credit $1/k$ when the exhaustive winner was one of them and zero otherwise.

\begin{table}[!tbp]\centering\small\setlength{\tabcolsep}{3pt}
\begin{adjustbox}{max width=\linewidth}\begin{tabular}{@{}lrrr@{}}\toprule
& Recovery & Expert & Gap $\geq 1$\\\midrule
All 24 orders & 100.0 & 71.3 & 93.3\\
Eight independent orders & 86.4 & 70.3 & 90.2\\
Two shifted $C_4$ blocks & 89.5 & 70.1 & 90.2\\
Two Williams blocks & 91.5 & 70.3 & 90.0\\
One shifted $D_4$ block & 93.1 & 70.6 & 90.5\\
\bottomrule\end{tabular}\end{adjustbox}
\caption{Generated rationales on four-summary SummEval menus. Recovery is agreement with the uniform-order winner. Expert columns give pairwise concordance (\%) over all strict rating differences or only differences of at least one point. Each eligible article receives equal weight.}\label{tab:rationale}
\end{table}

To measure agreement with experts, we compared the estimated ordering of each pair with the ordering induced by its two ratings. We gave a tied model ranking half credit and averaged first within article and then equally over eligible articles. Of the 278 pairs with unequal expert ratings, 77 differed by at least one point. These 77 pairs came from 26 articles.

The exhaustive judge exceeded chance agreement (50\%) on the 278 strict pairs by 21.3 percentage points $[12.7,28.9]$. Replacing independent orders by $D_4$ increased recovery of this judge's winner by 6.7 points $[2.8,10.8]$. The corresponding changes in expert agreement were $+0.2$ points $[-0.8,+1.3]$ over all strict pairs and $+0.3$ $[-2.0,+2.2]$ for gaps of at least one point. We used 12,000 paired article resamples and percentile intervals with $0.05/8$ in each tail across the four contrasts. These intervals condition on the cached conversations generated by deterministic decoding. The study differs from MT-Bench in both task and judge, so it cannot isolate the effect of requesting a rationale.

\section{Live serving and batch size}\label{app:serving-studies}
The time to a decision depends on the batches submitted to the judge, including orders that were unnecessary in retrospect.

\subsection{Live judging with a common stopping opportunity}\label{app:followup-design}

We timed the choice of one of four summaries and the choice of one of five dialogue replies. Both lists are small enough to check the decision against all orders.

Both tasks used Granite-3.3-8B and Qwen2.5-14B. We compared independent uniform proposals with a cache, Williams blocks and a random traversal without replacement. Each method reused the scores of any order it had seen. All three could stop when the lead in accumulated scores exceeded the number of unseen orders, as in Section~\ref{sec:finite-stopping}. We charged for every submitted prompt, including unused members of the last batch, and measured elapsed time through synchronization. We computed the exhaustive answer separately for validation. None of the schedules could consult it.

\subsubsection{Does the same score table apply at different batch sizes?}

For each of 40 SummEval articles a hash of candidate indices selected four distinct summaries before we consulted the ratings. We credited any summary tied for the highest mean rating across coherence, consistency, fluency and relevance. The two judges saw the same articles, so repeating the procedure on a second judge did not increase the number of independent articles.

For each judge we scored all 24 orders in batches of twelve and took the first maximizing candidate index in case of a tie. We ran the live schedules with batches of one and four. At exhaustion a live procedure required a lead greater than $10^{-10}$ in the accumulated scores. Otherwise it abstained. In each of the twelve combinations of judge, batch size and schedule, the live decision matched the reference on 39 of 40 articles and selected a highest-rated summary on 26 of 40 (65\%). Table~\ref{tab:live-summary-clock} includes the discrepant articles in the timing averages.

\begin{table}[htbp]\centering\small
\setlength{\tabcolsep}{3pt}\begin{adjustbox}{max width=\linewidth}\begin{tabular}{@{}lrrrr@{}}
\toprule
Judge & Batch & IID & Williams & Traversal \\
\midrule
Granite & 1 & 17.9 / 1.81 & 18.5 / 1.86 & 18.3 / 1.83 \\
Granite & 4 & 19.4 / 1.64 & 20.0 / 1.69 & 19.6 / 1.65 \\
Qwen & 1 & 18.0 / 2.38 & 18.4 / 2.42 & 18.3 / 2.41 \\
Qwen & 4 & 20.0 / 2.40 & 19.8 / 2.38 & 19.6 / 2.34 \\
\bottomrule\end{tabular}\end{adjustbox}
\caption{Mean distinct model calls and complete elapsed seconds per SummEval article. Each entry gives calls / seconds.}\label{tab:live-summary-clock}
\end{table}

To investigate the two discrepancies, we recomputed all orders at several batch sizes on those articles alone. For this check we called a winner unique if its \emph{mean} score exceeded the runner-up's by more than $10^{-10}$. On the discrepant Granite article, the mean gap stayed below $1.2\times10^{-16}$ at batch sizes one, four and twelve. The live procedure abstained, whereas the reference selected an index. On the discrepant Qwen article the leading summaries exchanged places between batches of one and twelve, with absolute gaps of 0.010 and 0.056, respectively. A certificate applies to the table of scores on which the procedure ran. A change of batch size can change that table and hence the winner.

\subsubsection{Do the dialogue judges change their choices across batches?}

To measure batch sensitivity across a complete panel, we rescored every dialogue in the USR PersonaChat collection~\citep{mehri-eskenazi-2020-usr}. Each of 60 contexts offered five distinct replies with three independent human ratings of overall quality per reply. We credited any reply attaining the largest mean human rating.

On one NVIDIA L40S, each judge scored all 120 orders per dialogue in batches of twelve. The reference selected the reply with the largest mean probability unless the gap between the two highest means was at most $10^{-5}$, in which case it abstained. We then scored every order again in batches of four, holding the padded token width fixed for each item. On both judges, all 60 winners were unique and remained the same at both batch sizes. Each of the three live schedules recovered all 60 reference winners. At both batch sizes, the selected reply received the highest mean human rating on 44 dialogues for Granite and 46 for Qwen.

\paragraph{Time to a decision.}
Each schedule checked the certificate after every twelve newly scored orders. The elapsed time included tokenization, forward passes and synchronization. For traversal, cached independent sampling and Williams, respectively, the mean times per Granite decision were 3.571, 3.545 and 3.568 seconds. The corresponding means for Qwen were 4.032, 4.033 and 4.039 seconds. All four adjusted intervals for the percentage of time saved by traversal included zero and lay between $-2.35\%$ and $+1.81\%$ (Table~\ref{tab:live-matched}).

The cache helps explain why independent proposals and traversal took nearly the same time. As long as proposals are uniform and independent, the next proposal that misses the cache is uniform among unseen orders. Until the procedure falls back on completing the list of remaining orders, the main cost of a repeated proposal is thus the lookup on the host. Even a difference in the number of orders needed may leave the return time unchanged. For example, if two schedules first establish the winner on the tenth and twelfth new orders of a batch, both return it after the twelfth.

Even when every schedule reproduced the judge's decision on PersonaChat, Granite selected a top-rated reply on only 44 of 60 dialogues and Qwen on 46. Both selected a top-rated summary on 26 of 40 articles. These counts credit any answer tied for the highest human rating.

\end{document}